\PassOptionsToPackage{table}{xcolor}
\documentclass{article}

\usepackage{iclr2027_conference,times}

\usepackage{microtype}
\usepackage{amsmath,amssymb,amsfonts}
\usepackage{mathtools}
\usepackage{booktabs}
\usepackage{multirow}
\usepackage{graphicx}
\usepackage{subcaption}
\usepackage[table]{xcolor}
\usepackage{enumitem}
\usepackage{algorithm}
\usepackage{algpseudocode}
\usepackage{adjustbox}
\usepackage{url}
\usepackage{hyperref}
\usepackage{listings}
\usepackage[normalem]{ulem}
\usepackage{ifthen}
\usepackage{xspace}
\usepackage{tikz}

\usepackage{float}
\usepackage{placeins}
\usepackage{tablefootnote}

\iclrfinalcopy
\AddToHook{cmd/maketitle/after}{\lhead{Preprint}}

\title{
\attack{}: Automated, Constrained and Hard-Label Attacks on Tabular Models
}

\newcommand{\chat}{\textsc{CHAT}\xspace}
\newcommand{\chatwb}{\textsc{CHAT}\textsubscript{WB}\xspace}
\newcommand{\chatbb}{\textsc{CHAT}\textsubscript{BB}\xspace}
\newcommand{\attack}{\chat}
\newcommand{\attackwb}{\chatwb}
\newcommand{\attackbb}{\chatbb}
\newcommand{\cgba}{CGBA\xspace}
\newcommand{\tabref}[1]{Table~\ref{#1}}

\newcounter{examplepanel}
\newcommand{\examplepanel}[2]{%
  \par\addvspace{2pt}%
  \begingroup
  \setlength{\fboxsep}{2pt}%
  \setlength{\fboxrule}{0.3pt}%
  \noindent\fcolorbox{black!35}{black!3}{%
    \begin{minipage}{\dimexpr\linewidth-2\fboxsep-2\fboxrule\relax}
      \normalfont\small
      \setlength{\parindent}{0pt}%
      \setlength{\parskip}{0pt}%
      \setlength{\abovedisplayskip}{2pt}%
      \setlength{\belowdisplayskip}{2pt}%
      \setlength{\abovedisplayshortskip}{0pt}%
      \setlength{\belowdisplayshortskip}{2pt}%
      \refstepcounter{examplepanel}%
      \textbf{Example, step \theexamplepanel: #1.}\enspace
      #2
    \end{minipage}%
  }%
  \endgroup
  \par\addvspace{2pt}%
}

\newcommand{\secref}[1]{\S\ref{#1}\xspace}
\newcommand{\appref}[1]{App.~\ref{#1}\xspace}
\newcommand{\eqnref}[1]{Eq.~\ref{#1}\xspace}

\renewcommand{\tabref}[1]{Table~\ref{#1}\xspace}
\newcommand{\algoref}[1]{Alg.~\ref{#1}\xspace}

\newcommand{\C}{\mathcal{C}}
\newcommand{\CLLM}{\mathcal{C}_{\mathrm{LLM}}}
\newcommand{\Cgold}{\mathcal{C}_{\mathrm{gold}}}

\newcommand{\Cstruct}{\mathcal{C}_{\mathrm{struct}}}

\author{Roy Lahmy, Daniel Deutch, and Mahmood Sharif\\
Tel Aviv University}

\date{}

\begin{document}
\raggedbottom
\maketitle

\begin{abstract}

Evaluating tabular models' adversarial robustness is particularly challenging, as input perturbations must satisfy domain constraints (i.e., semantic relationships between features) to reflect realistic samples.
Most existing attacks rely on manually created constraints which are inherently limited. Moreover, as they rely on model gradients or output scores, existing attacks are inadequate for practical settings where only hard labels are available.
We address the first challenge by leveraging a large language model (LLM) to automatically mine rich, high-quality constraints.
Our evaluation of constraints derived for three datasets from TabularBench shows that LLM-generated constraints almost fully capture manual constraints, cover additional critical constraints not found manually, and score highly on quality assessment by domain experts.
We address the second challenge by proposing the first hard-label practical black-box attack on tabular models.
By interweaving a misclassification-aware projection method for satisfying constraints and a leading hard-label attack from vision (CGBA), our attack, termed \attack{}, achieves higher constrained attack success rates than the state-of-the-art white-box attack (CAA) on three datasets and eight models each, both defended and undefended.

\end{abstract}

\section{Introduction}

Tabular models are commonly used in critical domains such as finance and security \citep{tabularbench2024}.
Hence, it is critical to reliably evaluate their adversarial robustness to evasive inputs---i.e. adversarial examples \citep{szegedy2014intriguing,goodfellow2015explaining}.
Yet, such evaluations are obstructed by several challenges:
\emph{(1)} To ensure adversarial examples pose a realistic risk, they must satisfy domain-specific relational constraints (e.g., a subset of features may need to sum up to one), but these are often defined manually \citep{tabularbench2024,moeva2022, fence2022} or lack comprehensiveness and precision \citep{cafa2024},
\emph{(2)} Attempts to satisfy relational constraints may harm other attack objectives (mainly, adversarial example candidates may no longer be misclassified)
; and
\emph{(3)} Evaluation should simulate the realistic setting where only hard labels are returned by black-box models~\citep{boundaryattack2018,hopskipjump2020}. %

Our work tackles these problems by proposing the \attack{} attack framework (\secref{sec:method}).
\attack{} leverages large language models (LLMs) to automate the mining of comprehensive, high-quality constraints (\secref{sec:constraint-generation}).
For comprehensiveness, \attack{} iterates over all features and queries the LLM for constraints involving each feature multiple times.
Subsequently, \attack{} searches for and attempts to repair possibly inaccurate constraints to maintain quality.
Our evaluation on three TabularBench datasets \citep{tabularbench2024} indeed shows that the LLM-generated constraints capture human-defined, so-called golden constraints as well as other critical ones undiscovered by humans (\secref{sec:Constraint-Quality}).

Off-the-shelf methods used to project adversarial example candidates often fail to preserve misclassification or satisfy constraints.
To produce realistic adversarial examples that satisfy constraints, \attack{} uses a cyclic projection (constraint repair) method that aims to iteratively satisfy constraints (\secref{sec:constraint-projection}). \space\space
Notably, \attack{}'s projection incorporates LLM assistance to simplify and reformulate constraints for solvers and misclassification-aware recovery to propose alternative attack candidates when projection hinders misclassification.

Existing attacks for tabular models are primarily tailored for white- or grey-box settings, where models are fully accessible \citep{caa2024,cafa2024} or expose prediction scores \citep{moeva2022}, respectively.
We develop a variant of \attack{} tailored for hard-label black-box settings by adapting \cgba{} (\citet{reza2023cgba}), a hard-label attack from vision.
Particularly, we find that \cgba{} often gets stuck in local optima when tested on tabular models.
Thus, we extend it by encouraging exploration through allowing temporary relaxation of the adversarial example's norm and enriching the search directions for evasive inputs (\secref{sec:cgba-extension}).

We combine \attack{}'s projection with established white-box methods for producing evasive inputs (\appref{app:experimental-details-settings}; yielding the \attackwb{} variant) as well as our adaptation of \cgba{} to tabular models under hard-label black-box settings (yielding \attackbb{}).
We evaluate both variants on three datasets with eight models each, both defended and undefended, and find that, in most settings tested, both \attackwb{} and \attackbb{} attain higher constrained attack success rate---i.e., portion of evasive adversarial examples that also satisfy constraints---compared to the state-of-the-art white-box attack CAA~\citep{caa2024} when fed with identical constraints (\secref{sec:experiments-attack-under-learned}).

\section{Related Work}

\textbf{Tabular attacks.}
Several attacks have been proposed for generating realistic adversarial examples satisfying domain constraints against tabular models through norm-bounded perturbations \citep{pierazzi20}.
CaFA \citep{cafa2024} mines logical constraints, perturbs inputs to evade classification, and projects them to create evasive samples.
CSP \citep{csp2021} follows a similar approach but uses a less expressive constraint formalism \citep{cafa2024}.
CAPGD \citep{caa2024} satisfies manual constraints by formulating them as objectives during optimization, MOEVA \citep{moeva2022} uses an evolutionary approach to produce attacks, and CAA \citep{caa2024} interweaves the two.
{
\citet{itzhakev2026coherence} use regression models to adjust interdependent features during attacks.} %
URET \citep{uret2023} and FENCE \citep{fence2022} employ manually defined transformations to satisfy constraints while transforming samples.
\citet{bostani2025} produce adversarial examples that preserve feature dependencies found through correlation analysis.

\providecommand{\hvYes}{\tikz[baseline=-0.55ex]{\fill (0,0) circle (0.65ex);}}
\providecommand{\hvNo}{\tikz[baseline=-0.55ex]{\draw[line width=0.45pt] (0,0) circle (0.65ex);}}
\providecommand{\hvPartial}{\tikz[baseline=-0.55ex]{\fill (0,0.65ex) arc[start angle=90,end angle=270,radius=0.65ex] -- cycle;\draw[line width=0.45pt] (0,0) circle (0.65ex);}}
\providecommand{\hvCompactHead}[1]{\shortstack[c]{#1}}

\begin{table}[h]
\centering
\caption{Comparing tabular attacks according to the settings they are applicable to (WB for white-box, BB-score for score-based black-box, and BB-label for hard-label black-box), the constraint types they cover (logical and/or arithmetic relations), and whether constraints are automatically produced.}
\label{tab:selected_attack_capabilities}
\begingroup
\hypersetup{hidelinks}
\fontsize{8}{9.5}\selectfont
\setlength{\tabcolsep}{1pt}
\renewcommand{\arraystretch}{1.0}
\begin{adjustbox}{max width=\textwidth}
\begin{tabular}{@{}l|*{3}{c}@{}|*{3}{c}@{}}
\toprule
& \multicolumn{3}{c}{Setting} & \multicolumn{3}{|c}{Constraints} \\
Method & WB & BB-score & BB-label
& \hvCompactHead{Logical}
& \hvCompactHead{Arithmetic}
& \hvCompactHead{Automatic}\\
\midrule
CaFA~\citep{cafa2024} & \hvYes & \hvNo & \hvNo & \hvYes & \hvNo & \hvYes \\ %
CAA / CAPGD~\citep{caa2024} & \hvYes & \hvNo & \hvNo & \hvYes & \hvYes & \hvNo \\ %
CSP~\citep{csp2021} & \hvYes & \hvNo & \hvNo & \hvYes & \hvNo & \hvYes \\ %
MOEVA~\citep{moeva2022} & \hvYes & \hvYes & \hvNo & \hvYes & \hvYes & \hvNo \\ %
URET~\citep{uret2023} & \hvYes & \hvNo & \hvNo & \hvNo & \hvPartial & \hvNo \\ %
\citet{bostani2025} & \hvYes & \hvNo & \hvNo & \hvPartial & \hvNo & \hvYes \\ %
FENCE~\citep{fence2022} & \hvYes & \hvNo & \hvNo & \hvNo & \hvYes & \hvNo \\ %
{Itzhakev~\citep{itzhakev2026coherence}} & \hvYes & \hvYes & \hvNo & \hvNo & \hvPartial & \hvPartial \\ %
\midrule
\textbf{\attack{} (ours)} & \hvYes & \hvYes & \hvYes & \hvYes & \hvYes & \hvYes \\ %

\bottomrule
\end{tabular}
\end{adjustbox}
\endgroup

\smallskip
\begin{minipage}{\textwidth}
\fontsize{8}{9.5}\selectfont
\hvYes~supported/reported; \hvPartial~partial/conditional; \hvNo~unsupported/not reported.%
\end{minipage}
\end{table}

{\tabref{tab:selected_attack_capabilities} summarizes the differences between \attack{} and prior work across multiple axes.}
Most attacks are applicable under permissive white-box settings \citep{cafa2024,caa2024,csp2021,uret2023,bostani2025,fence2022}, where models expose weights and gradients. By contrast, MOEVA and {Itzhakev et al.'s attack (\citeyear{itzhakev2026coherence})} are also applicable under stricter settings where models return classification scores \citep{moeva2022}.
Differently, \attack{} aims to tackle the least permissive and most practical setting, where models only return hard labels.

Existing attacks often rely on manually defined constraints \citep{caa2024,moeva2022} or transformations that do not violate domain constraints \citep{uret2023,fence2022}.
By contrast, approaches that automate constraint mining may fall short of capturing manual constraints {\citep{cafa2024,csp2021,bostani2025, itzhakev2026coherence}}, as their formalism may not be sufficiently rich.
As we show in \secref{sec:Constraint-Quality}, \attack{}'s constraints, generated using LLMs, are better at capturing manual constraints and beyond.

{
Counterfactual explanations show how inputs would need to change to receive different predictions, helping explain model decisions. Similar to counterfactual explanations, our attacks seek small input changes that alter model predictions, motivating us to examine how counterfactual methods address realism. \citet{verma2024counterfactual} review approaches that address counterfactuals through proximity to observed data, feasibility constraints, and causal relationships. The causal approach of \citet{karimi2021algorithmic} accounts for how changing one feature affects others, but requires a causal graph and structural equations that are often unavailable in practice. FACE \citep{poyiadzi2020face} finds feasible paths through observed data and allows users to specify additional restrictions, making its search dependent on the available examples and supplied rules. More recently, \citet{asael2026realistic} enforce realism using mined denial constraints, but their predicates cannot directly express arithmetic constraints (e.g., sums or ratios across features). Black-box recourse has also been studied using learned policies that can incorporate supplied causal constraints, but do not discover them automatically~\citep{verma2022amortized}. Our work also emphasizes realism; the constraint-mining and repair pipeline we develop for adversarial attacks could help counterfactual methods enforce more complex relations between features.
}

Overall, to our knowledge,  \attack{} is the first attack for generating realistic adversarial examples for tabular models through automatically mined constraints that also lends itself for assessing robustness under restricted hard-label black-box settings.

\textbf{Hard-label attacks in other domains.}\label{sec:Background-Black-Box}
Multiple decision-based attacks tailored for the hard-label black-box settings have been proposed in other domains, primarily in vision (e.g.,~\citet{boundaryattack2018,hopskipjump2020}).
We instantiate \attackbb{} using \cgba{}~\citep{reza2023cgba} due to its efficiency.
\cgba{} traverses the classification boundary through search along the estimated boundary normal with curvature-aware search along semi-circular paths in two dimensional
planes. \space
We find that vanilla \cgba{} fails to escape local optima encountered in low-dimensional tabular domains and propose solutions to enhance it.

\appref{app:addl_relwork} presents additional related work and provides more details.

\section{Problem Setup and Threat Model}
\label{sec:problem-setup}

Let $f:\mathcal X\rightarrow\mathcal Y$ be a tabular model and $(x,y)$ a correctly classified sample (i.e., $f(x)=y$). 
The adversary seeks an (untargeted) adversarial example $x'$ satisfying $f(x')\neq y$, which is close to the clean sample $x$ in a distance metric $D(\cdot, \cdot)$ (i.e., $D(x,x')\leq\epsilon$).
We consider scaled $L_2$ distance, where numerical features are min-max normalized to $[0,1]$, in line with prior work \citep{tabularbench2024}.

The attacker receives structural constraints $\Cstruct$ specifying feature types, ranges, categorical domains, and immutability. A constraint is a Boolean predicate $c(z;x)$, where dependence on the original sample $x$ permits restrictions on allowed modifications. For any constraint set $\mathcal C$, define
\[
\mathcal F(\mathcal C;x)
=
\{z\in\mathcal X : c(z;x)=1 \text{ for every } c\in\mathcal C\}.
\]
Adversarial examples must satisfy the structural constraints, i.e., $x'\in\mathcal F(\Cstruct;x)$.

We consider attacks under both white- and black-box settings.
In both attack settings, the attacker receives the schema information (i.e., feature descriptions), necessary for using the model, and a held-out set of unlabeled samples. 
The attacker must infer the feature interdependencies that valid adversarial examples should satisfy from this information.
We denote the manually specified golden constraints %
by $\Cgold$. These constraints are hidden from the attacker during both constraint generation and attack construction and are used only for evaluation.

\section{\chat{}}
\label{sec:method}

\chat{} has three components: constraint generation using LLMs, cyclic projection with
recovery, and extension to hard-label black-box settings. 
Using the schema information and held-out clean samples, \chat{} first mines relational constraints ($\CLLM$ denotes the retained set). 
Once mining is complete, the attack seeks an adversarial example $x'$ satisfying
\begin{equation}
\label{eq:attack-objective}
f(x')\neq y,\qquad
D(x,x')\leq\epsilon,\qquad
x'\in\mathcal F(\Cstruct\cup\CLLM;x).
\end{equation}
For benchmark evaluation, we additionally assess the same misclassification and distance conditions together with feasibility under $\Cstruct\cup\Cgold$. We report success under $\Cgold$ and $\CLLM$ separately. 

\subsection{Constraint Generation}
\label{sec:constraint-generation}

\examplepanel{Setup and classifier}{
Consider synthetic rows \((O,T,C,r,V)\): open, total, and closed account
counts, the open-account ratio, and the verified-account count.
For illustration, assume all five features are mutable and let
\[
 x_{\texttt{origin}}=(2,10,8,0.2,2),\qquad
 f(z)=\mathbf 1[2O-V\ge5].
\]
The original label is \(0\); an adversarial row must have \(2O-V\ge5\). 
The perturbation budget is \(\epsilon=0.5\) under range-normalized distance
from \(x_{\texttt{origin}}\).
\appref{app:running-example} gives the schema, metric, and full calculations.
}
We perform LLM-assisted constraint generation iteratively across features
using o3 (\appref{app:o3-details}).
For feature $i$, we construct a textual description $s_i$ containing its name, semantic meaning, type (real-valued, integer-valued, or categorical), range, units (USD, kg/m$^2$, etc.), the meaning of categorical values, and three clean samples.
These descriptions provide semantic information required to infer relationships between features.
We then loop over each feature $k$ times, and for every feature $i$, we query the LLM for a constraint using a prompt containing $s_i$ and the descriptions of all other features. The prompt asks for relational constraints involving feature $i$, returned as a Python boolean validator alongside a short description. To avoid contamination, we use a model whose training data cutoff predates the evaluation benchmark (\appref{app:constraint-generation-details}).
For $n$ features, this process yields an initial set of $n\times{}k$ candidate constraints, with potentially redundant or incorrect ones.  %

\examplepanel{Generate}{
For the open-account feature \(O\), an LLM proposes \(O<T\):
the number of open accounts is strictly smaller than the total. 
}

To facilitate correctness, we take several measures.
First, we execute every candidate constraint $c$ on a held-out clean set $\mathcal D_{\mathrm{hold}}$ and require
\[
    \frac{1}{|\mathcal D_{\mathrm{hold}}|}
    \sum_{x\in\mathcal D_{\mathrm{hold}}}
    \mathbf 1[c(x)=1]
    \ge 1 - \tau,
\]
where $\tau\approx0$ tolerates rare data errors and extreme cases that could otherwise discard useful constraints. For a failing constraint, we re-query the LLM with the description, code, errors, and both passing and failing samples, and ask for a minimal repair, discarding constraints after failed repairs or LLM refusal. We attempt only one repair to prevent overfitting the observed samples or introducing loose tolerances.
After $k$ iterations, the LLM is queried to simplify constraints or propose additional ones. Each change or addition also undergoes validation and repair.

\examplepanel{Validate and refine}{
A clean row with \(O=T=5\) rejects \(O<T\); one repair gives \(O\le T\).
Refinement adds \(c_R:\ r=O/T\) for \(T>0\), with \(O=r=0\) at \(T=0\).
Other feature queries yield \(c_P:\ T=O+C\) and \(c_V:\ O\le V\).
}

As we generate each constraint independently from previous ones, redundant ones might emerge.\footnote{Supplying all previously accepted constraints caused \space the growing constraint history to dominate the context and progressively reduce constraint diversity.}
To address this, we attempt to remove redundant constraints. Using dense retrieval, we select, for each constraint $c$, the most similar constraints by its description. For each retrieved constraint $c_i$, an SMT (satisfiability modulo theories) solver~\citep{z3solver2008} checks whether $c$ implies $c_i$. We remove $c_i$ as redundant only if it is implied by a retained constraint. %

Finally, we query the LLM to judge if the constraint is semantically meaningful and correct; if the response is negative, we remove it.

\examplepanel{Remove redundancy}{
Since \(C\ge0\), the retained \(c_P:\ T=O+C\) implies \(O\le T\).
The weaker bound is removed. After the semantic checks, three distinct
relationships remain: the ratio \(c_R\), partition \(c_P\), and
verification rule \(c_V\).
}

\appref{app:constraint-generation-algorithm} presents the complete constraint-generation algorithm.%

\subsection{Constraint Projection}
\label{sec:constraint-projection}

In both white- and black-box settings, \attack{} first generates an attack candidate subject to structural constraints and the perturbation budget, then projects onto $\CLLM$. A single perturbation–projection cycle suffices if successful. If the projection procedure cannot recover a valid adversarial example, a restart step, described below, freezes a selected feature, resumes the base attack, and reattempts projection.

When the base attack first generates an attack candidate, it may violate $\CLLM$, while repairing violations may restore %
correct prediction. To address this, \attack{} combines cyclic feasibility repair with misclassification-aware recovery and LLM assistance to seek a point satisfying \eqnref{eq:attack-objective}.

\textbf{Approximate cyclic repair (projection).} Constraints often involve a small number of features. Cyclic projection exploits this sparsity by solving small local problems and incorporating interacting constraints as needed. Starting from an attack candidate, we select a violated relation and optimize only its mutable features, keeping all other  features (as defined in $\Cstruct$) fixed. Each local repair balances between proximity to the current candidate \(x\) and proximity to the original sample $x_{\texttt{origin}}$: \space
\[
\begin{aligned}
\min_{x'}\quad&
\tfrac12\|W(x'-x)\|_2^2+\tfrac12\|W(x'-x_{\texttt{origin}})\|_2^2\\
\text{s.t.}\quad&
c(x';x_{\texttt{origin}})=1 \quad \forall c\in\mathcal A,\\
&x'\in\mathcal F(\Cstruct;x_{\texttt{origin}}),\\
&x'_i=x_i \quad \forall i\notin S,
\end{aligned}
\]
where \(W\) normalizes features by their ranges, \(\mathcal A\) is the constraint group currently targeted by cyclic projection, and \(S\) contains the features allowed to change. The first term limits disruption of the attack candidate; the second discourages drift from the original example.

After each repair, we recheck all learned constraints. Previously satisfied relations that are now violated are added to the local problem. If satisfying them requires changing additional features, we expand \(S\) and repair the interacting relations jointly. Cycling \space through the remaining violations exploits sparse feature dependencies while accounting for their interactions. The cycle terminates when a full pass fails to reduce the number of violated constraints. %

\examplepanel{Project and include an interacting constraint}{
Attack \(v=(6,10,4,0.2,3)\)
violates \(c_R,c_V\). Repair \(S=\{O,T,r\}\), fixing \(C=4,V=3\):
\[
 (6,10,0.2)\xrightarrow{c_R}(2,10,0.2)
 \xrightarrow{\{c_R,c_P\}}(2,6,1/3)=p_0|_S.
\]
First repair breaks \(c_P\), so it joins the local problem.
Joint repair restores feasibility but loses misclassification.
}

\textbf{LLM-assisted refinement of constraint formulation.} \space\space
Mathematically equivalent representations can differ in solver efficiency and, for fast numerical solvers such as Couenne (\citet{couenne2009}), stability. For instance, for scalar values \(a,b,t\) with \(b\neq0\), the relation \(a/b=t\) can be expressed as \(a=bt\), avoiding explicit division by a potentially small denominator that might hinder our solver. In general, constraint reformulation can improve solver performance while preserving the original problem's semantics~\citep{liberti2009reformulations,bjorner2023preprocessing}. When ordinary repair fails, the LLM proposes alternative formulations for the solver, while the original executable constraints remain unchanged and are used to validate proposed repairs. \space After a fixed number of unsuccessful reformulation attempts, we query the LLM once for values that satisfy the active constraints with minimal change. A proposed candidate repair is accepted only if it satisfies the original active predicates and structural constraints, then continues through the cyclic procedure.
\examplepanel{Assist failed solver call}{
If \(c_R\) fails near \(T=0\) (instability), the LLM reformulates:
\[
 \begin{cases}
 O=r=0,&T=0,\\
 r=O/T,&T>0
 \end{cases}
 \xrightarrow{\text{LLM}}
 O=rT,\quad r\le T.
\]
Here, \(r\le T\) enforces \(r=0\) when \(T=0\).
}

\textbf{Recovery of misclassification.} Recovery is triggered when projection moves an attack candidate into the non-adversarial region (We invoke recovery only in this case because it is substantially slower on average than ordinary projection.) Recovery is a neighborhood search for candidates that remain adversarial after repair. \chat{} samples Gaussian perturbations over the mutable features to obtain candidates \(q_i\), retains those that remain adversarial, and computes their local projection \(p_i\). Samples already satisfying the constraint group \(\mathcal A\) \space and perturbation budget bypass repair. If no repair succeeds, the next search is centered on the adversarial sample with the smallest repair distance \(\|W(q_i-p_i)\|_2\), with increased sampling spread. A repaired point that preserves misclassification, satisfies the active relations, and remains within the perturbation budget resumes the cyclic procedure. Exploration continues until recovery succeeds or its budget is exhausted. Recovery uses only predicted labels and therefore applies under both threat models.%

\examplepanel{Recover, reanchor, and succeed locally}{
With \(C=4,V=3\), recall that repair enforces \(T=O+C\) and
\(r=O/T\), thus we show only \((O,T,r)\). We sample several perturbations. For the first sample, $q_1$:
\[
 q_1|_S=(5,9,0.4)\ \longmapsto\ p_1|_S=(3,7,3/7).
\]
The sample is adversarial; its repair is not. Its repair distance \(\|W(q_1-p_1)\|_2\simeq0.144\) is smaller
than the earlier \(\|W(v-p_0)\|_2\simeq0.313\). If this is the best failed pair (\(q_i,p_i\)),
re-center the search at \(q_1\) and sample from this new center.
From it, sample and repair the same coordinates. Assume we sampled:
\[
 q_2|_S=(5,9,0.6)\ \longmapsto\ p_2|_S=(4,8,0.5).
\]
Now \(p_2\) is adversarial and satisfies \(c_R,c_P\).
Cyclic projection continues:
\(c_V\) still fails because \(O=4>V=3\).
}
\textbf{Constraint-informed restarts.} Among constraints with failed recovery (i.e. exhausted recovery budget), we select the one whose repairs caused the largest cumulative increase in distance from the original example. We freeze its eligible feature (to the projection result that lost misclassification) contributing most to that distance during subsequent base-attack steps. We then continue the search from the point that lost misclassification, with additional steps of the underlying base attack, holding that feature fixed and retaining earlier freezes. This encourages the attack to find candidates through alternative feature changes, while keeping the perturbation budget anchored to $x_{\texttt{origin}}$.

\examplepanel{Assign blame, restart, and accept}{
Repair \(c_V\), now changing only \((O,V)\). Including \(c_R,c_P\)
forces \(O=4\), giving \(p_3|_{\{O,V\}}=(4,4)\). \footnote{Although \(c_R,c_P\) constraints are not included initially, subsequent steps will violate them, requiring the projection to account for both, thus restricting $O$. }
Every feasible local repair has \(2O-V\le4\): misclassification cannot be locally found, thus recovery exhausts.
Blame \(c_V\) and freeze its larger contributor, \(V=4\), in the base attack.
Another run of the base attack from \(p_3\), with \(V=4\) fixed,
can yield \(v^+\), which is then projected to \(p^+\):
\[
 v^+=(5,10,5,0.5,4)\ \longmapsto\ p^+=(5,10,5,0.5,5).
\]
Projection may change the attack-frozen \(V\). The final row satisfies
all three constraints, remains adversarial (\(2O-V=5\)), and lies
within the original budget (\(D\simeq0.474<0.5\)).
}

We repeat the perturbation–projection cycle until a valid adversarial example is found, the perturbation stage fails to produce an attack candidate, no further constraint-informed restart is possible, or the limit of 20 cycles is reached.

The complete projection and recovery algorithm is included in \appref{app:constraint-projection-algorithm}.%

\subsection{Label-Only \cgba{} Extensions}
\label{sec:cgba-extension}
For the label-only base attack, we adapt \cgba{} (see \secref{sec:Background-Black-Box}) \space from image classifiers by enforcing tabular structural constraints. \cgba{} searches a local semi-circle to reduce the distance between the current adversarial boundary point and the clean input. However, we found that this search can stall on local optima when it fails to find a closer adversarial boundary point.
We hypothesize that two properties of tabular data make local minima stalling likely: low effective dimensionality limits alternative search directions, while mixed continuous and integer features make small geometric updates unreliable, since rounding can map distinct proposals to the same point.
Our extensions are twofold, and operate within the base attack:

\begin{itemize}
    \item
    \textbf{Multi-Hop Boundary Walk:} Requiring every perturbation step to reduce distance can prevent exploration of other boundary regions. At each hop, we move outward in a new direction away from the clean input to find an adversarial point, then use binary search toward the clean input to reach another point on the boundary, potentially farther from the clean input. Continuing for several hops allows temporary increases in distance to explore regions that strictly improving steps might miss, while retaining the closest attack candidate found across all searches. The full details are in \appref{app:cgba-algorithm-multi-hop}. %
    \item
    \textbf{Multi-Direction Semicircle Search:} Relying on a single estimated normal to the classifier's decision boundary to guide the semicircle search may miss useful directions, especially with few mutable features. Searching additional planes provides alternative routes toward closer adversarial points.
    Besides \cgba{}'s estimated normal, we try directions based on individual mutable features and random combinations thereof. Each direction is made perpendicular to the line connecting the original example and the current candidate. Full details are in \appref{app:cgba-Multi-Direction-Semicircle-Search}; \algoref{alg:cgba-extensions} provides the complete algorithm.
\end{itemize}

\section{Experiments}
\label{sec:experiments}

\paragraph{Setup.}
We evaluate on three TabularBench datasets---URL, LCLD, and WiDS---using four model architectures: TabTransformer, VIME, RLN, and STG, under standard and adversarial training~\citep{tabularbench2024}.
Following TabularBench, we evaluate 500 samples per dataset over three attack seeds. \space
TabularBench provides 14, 9, and 31 golden constraints, respectively, per dataset, all manually created; \attack{} produced 124, 62, and 158 constraints, respectively, using the LLM. \space
We follow TabularBench's attack settings~\citep{tabularbench2024}, using scaled $L_2$ distance with $\epsilon=0.5$.
{Following TabularBench's evaluation protocol~\citep{tabularbench2024}, we measure constrained ASR, which is the fraction of inputs whose final outputs are misclassified, satisfy constraints, and remain within budget. This includes initially misclassified inputs; excluding such inputs leaves the attack rankings in \tabref{tab:learned-constraint-attacks} and \tabref{tab:end-to-end-attacks} unchanged.} We compare against the state-of-the-art attack, CAA, and its components, CAPGD and MOEVA, covering combined, gradient-based, and evolutionary constrained attacks~\citep{caa2024,moeva2022}. CAA matches or exceeds both components in all 24 settings when averaged over three seeds. We therefore omit their standalone results from the main tables. {Our baseline selection follows TabularBench's \citep{tabularbench2024} setting with complex relational constraints. Direct comparison with several relevant attacks requires adaptation, see \appref{app:addl_relwork}.}
\space Attack settings are detailed in \appref{app:experimental-details}.

\begingroup
\setlength{\intextsep}{6pt}
\setlength{\textfloatsep}{8pt}
\setlength{\floatsep}{6pt}
\captionsetup[table]{skip=4pt}
\subsection{Constraint Quality}
\label{sec:Constraint-Quality}

We first ask about the quality of our mined constraints: can the automatically learned constraints preserve valid data, detect inconsistencies, and uncover useful restrictions overlooked by manual rules? We examine these questions through behavioral comparisons and domain informed judgments.

\subsubsection{Completeness and soundness.}

Following the empirical evaluation framework of CaFA~\citep{cafa2024}, we assess two complementary evaluation components: \textbf{completeness} to measure acceptance of held out clean rows, while \textbf{soundness} measures rejection of generated golden constraint violations. \space We use 1,000 clean rows per dataset for completeness and generate soundness samples from 100 separate seed rows. \appref{app:quality-samples-dc} details how violating samples are generated.

We compare $\CLLM$ to denial constraints (DCs) and conformance constraints (CCs) (described in \appref{app:constraint-discovery}). DCs rule out combinations of feature comparisons that should not occur within or across records~\citep{denialconstraints2013}, whereas CCs capture statistical regularities by bounding approximately invariant linear combinations of numerical features~\citep{conformanceconstraints2021}. Together, these baselines test how effectively logical and statistical rules learned from data capture the golden constraints compared with our method. DCs suffer from exponential mining growth for each new column added, and thus we measure only on LCLD with some feature selection. CC hyper-parameters are selected based on over 500 different combinations, chosen by the best mean over completeness and soundness.

\begin{table}[!htb]
\centering
\small
\setlength{\tabcolsep}{4pt}
\caption{Completeness and soundness of \chat{}'s $\CLLM$ and the two constraint-mining baselines across the three datasets. Pooled soundness weighs each generated invalid sample equally; per-target soundness weighs each golden relation yielding generated invalid samples equally. We show several DC constraint counts \space to control completeness and soundness. Full results appear in \appref{app:dc-full-results}.}
\label{tab:constraint_quality}
\begin{tabular}{llrrrccc}
\toprule
 & & & \multicolumn{2}{c}{Evaluated samples } & & \multicolumn{2}{c}{Soundness} \\
\cmidrule(lr){4-5} \cmidrule(lr){7-8}
Dataset & Method & \#Constr. & Invalid & Clean & Compl. & Pooled & Per-target \\
\midrule
\multirow{5}{*}{LCLD} & \chat{}'s $\CLLM$ & 62 & \multirow{5}{*}{2,475} & \multirow{5}{*}{1,000} & 0.999 & 1.000 & 1.000 \\
 & \multirow{3}{*}{Denial constraints} & 1,000 &  &  & 0.914 & 0.226 & 0.239 \\
 &  & 5,000 &  &  & 0.662 & 0.560 & 0.606 \\
 &  & 10,000 &  &  & 0.453 & 0.699 & 0.738 \\
 & Conformance constraints & 180 &  &  & 0.734 & 0.615 & 0.667 \\
\midrule
\multirow{2}{*}{URL} & \chat{}'s $\CLLM$ & 124 & \multirow{2}{*}{829} & \multirow{2}{*}{1,000} & 0.997 & 0.975 & 0.699 \\
 & Conformance constraints & 674 &  &  & 0.930 & 0.876 & 0.922 \\
\midrule
\multirow{2}{*}{WiDS} & \chat{}'s $\CLLM$ & 158 & \multirow{2}{*}{7,384} & \multirow{2}{*}{1,000} & 0.984 & 0.999 & 0.999 \\
 & Conformance constraints & 4,843 &  &  & 0.723 & 0.637 & 0.675 \\
\bottomrule
\end{tabular}
\end{table}

The results in \tabref{tab:constraint_quality} show that \chat{} combines high clean-row acceptance (98.4--99.9\%) with high violation detection (97.5--100\%). Across almost all tested golden constraints, the LLM-generated constraints detect nearly all generated violations. The evaluated DC and CC configurations exhibit a stronger trade-off between these objectives. However, this detection advantage has two exceptions in URL with lower per constraint soundness (indicated by per-target soundness) \space than CC's. This was due to the LLM failing to capture two hard-to-violate constraints.\footnote{The two missed constraints were harder to violate, resulting in fewer invalid samples and explaining the difference between the per-target and pooled URL results.}

In the reverse direction, we test whether golden constraints identify violations of learned constraints. \tabref{tab:constraint_quality_reverse} (\appref{app:coverage-beyond-golden}) shows that violations of \space learned constraints were missed by the golden constraints. The golden constraints reject 88.5\%, 11.5\%, and 66.4\% of these generated samples on LCLD, URL, and WiDS, respectively. This showcases that the LLM produces constraints not captured by the golden constraints.

\subsubsection{Professionals and LLM validity check.} 
To assess constraint correctness, we ask domain professionals and {five LLMs to evaluate learned and golden constraints. Each LLM judges 20 sampled learned constraints and all golden constraints per dataset}. These judgments provide qualitative evidence of their domain validity.

\begin{table}[!htb]
\centering
\small
\setlength{\tabcolsep}{4pt}
\caption{One professional per domain and {mean LLM True rates from the same five judges for learned and golden constraints}. Full professional and LLM summary results appear in \appref{app:realism-judgments}.}
\label{tab:professional-realism-judge}
\begin{tabular}{lrrrrrrrr}
\toprule
 & \multicolumn{4}{c}{Professional judge} & \multicolumn{4}{c}{LLM judge} \\
\cmidrule(lr){2-5}\cmidrule(lr){6-9}
 & \multicolumn{2}{c}{Learned} & \multicolumn{2}{c}{Golden} & \multicolumn{2}{c}{Learned} & \multicolumn{2}{c}{Golden} \\
\cmidrule(lr){2-3}\cmidrule(lr){4-5}\cmidrule(lr){6-7}\cmidrule(lr){8-9}
Dataset & $n$ & True rate & $n$ & True rate & $n$ & True rate & $n$ & True rate \\
\midrule
LCLD & 20 & 0.950 & 9 & 1.000 & 20 & {0.800} & 9 & {0.956} \\
URL & 20 & 0.950 & 10 & 0.900 & 20 & {0.930} & 14 & {0.700} \\
WiDS & 20 & 0.900 & 10 & 1.000 & 20 & {0.830} & 31 & {0.994} \\
\bottomrule
\end{tabular}
\end{table}

\tabref{tab:professional-realism-judge} supports the validity of $\CLLM$---{professional and LLM assessments deem learned constraints as valid roughly as often as golden constraints. For sensitivity analysis we mine LCLD constraints across three independent runs, finding that learned constraints are mostly consistent (\appref{app:repeated-mining}).}%

\subsection{Attacking Under Identical \space Learned Constraints}

\label{sec:experiments-attack-under-learned}

This comparison tests how effectively complete attack pipelines optimize using the same learned 
constraints. Every method receives the same learned constraints and is evaluated on the same set of learned constraints.  %

\begin{table}[!htb]
\centering
\fontfamily{lmr}\selectfont
\scriptsize
\setlength{\tabcolsep}{2.2pt}
\renewcommand{\arraystretch}{1.04}
\caption{
Constrained success under identical learned constraints. Constrained ASR percentages
are averaged over three seeds. %
All attacks receive $\CLLM$ as input and the constrained ASR is computed w.r.t.\ $\CLLM$.
}
\label{tab:learned-constraint-attacks}
\resizebox{0.89\textwidth}{!}{%
\begin{tabular}{lllrccr}
\toprule
Dataset & Model & Training & Clean Acc. (\%)
& \cellcolor{gray!10}\textsc{\chat}\textsubscript{WB} & \cellcolor{gray!10}\textsc{\chat}\textsubscript{BB} & CAA180 \\
\midrule
\multirow{8}{*}{URL}
& TabTransformer & Adv. & 95.4 & \cellcolor{gray!10}\hspace{2pt}\mbox{\textbf{52.2} (+14.9)}\hspace{2pt} & \cellcolor{gray!10}\hspace{2pt}\mbox{42.9 (+5.6)}\hspace{2pt} & 37.3 \\
& TabTransformer & Std & 94.6 & \cellcolor{gray!10}\hspace{2pt}\mbox{91.5 (+13.3)}\hspace{2pt} & \cellcolor{gray!10}\hspace{2pt}\mbox{\textbf{93.4} (+15.2)}\hspace{2pt} & 78.2 \\
& VIME & Adv. & 94.8 & \cellcolor{gray!10}\hspace{2pt}\mbox{25.0 (+0.9)}\hspace{2pt} & \cellcolor{gray!10}\hspace{2pt}\mbox{\textbf{28.7} (+4.7)}\hspace{2pt} & 24.1 \\
& VIME & Std & 94.0 & \cellcolor{gray!10}\hspace{2pt}\mbox{\textbf{43.6} (+8.6)}\hspace{2pt} & \cellcolor{gray!10}\hspace{2pt}\mbox{40.3 (+5.3)}\hspace{2pt} & 35.0 \\
& RLN & Adv. & 96.8 & \cellcolor{gray!10}\hspace{2pt}\mbox{\textbf{50.8} (+12.3)}\hspace{2pt} & \cellcolor{gray!10}\hspace{2pt}\mbox{41.4 (+2.9)}\hspace{2pt} & 38.5 \\
& RLN & Std & 96.0 & \cellcolor{gray!10}\hspace{2pt}\mbox{\textbf{90.5} (+19.3)}\hspace{2pt} & \cellcolor{gray!10}\hspace{2pt}\mbox{79.3 (+8.1)}\hspace{2pt} & 71.2 \\
& STG & Adv. & 95.4 & \cellcolor{gray!10}\hspace{2pt}\mbox{\textbf{8.9} (+0.7)}\hspace{2pt} & \cellcolor{gray!10}\hspace{2pt}\mbox{8.9 (+0.6)}\hspace{2pt} & 8.3 \\
& STG & Std & 94.6 & \cellcolor{gray!10}\hspace{2pt}\mbox{\textbf{48.4} (+15.7)}\hspace{2pt} & \cellcolor{gray!10}\hspace{2pt}\mbox{39.5 (+6.9)}\hspace{2pt} & 32.7 \\

\midrule
\multirow{8}{*}{LCLD}
& TabTransformer & Adv. & 74.4 & \cellcolor{gray!10}\hspace{2pt}\mbox{30.2 (+3.6)}\hspace{2pt} & \cellcolor{gray!10}\hspace{2pt}\mbox{\textbf{31.1} (+4.5)}\hspace{2pt} & 26.6 \\
& TabTransformer & Std & 69.6 & \cellcolor{gray!10}\hspace{2pt}\mbox{\textbf{96.1} (+14.3)}\hspace{2pt} & \cellcolor{gray!10}\hspace{2pt}\mbox{\textbf{96.1} (+14.3)}\hspace{2pt} & 81.8 \\
& VIME & Adv. & 63.2 & \cellcolor{gray!10}\hspace{2pt}\mbox{\textbf{90.6} (+10.2)}\hspace{2pt} & \cellcolor{gray!10}\hspace{2pt}\mbox{89.4 (+9.0)}\hspace{2pt} & 80.4 \\
& VIME & Std & 67.0 & \cellcolor{gray!10}\hspace{2pt}\mbox{87.1 (+1.7)}\hspace{2pt} & \cellcolor{gray!10}\hspace{2pt}\mbox{\textbf{93.1} (+7.7)}\hspace{2pt} & 85.4 \\
& RLN & Adv. & 68.6 & \cellcolor{gray!10}\hspace{2pt}\mbox{\textbf{38.1} (+4.9)}\hspace{2pt} & \cellcolor{gray!10}\hspace{2pt}\mbox{34.2 (+1.0)}\hspace{2pt} & 33.2 \\
& RLN & Std & 69.4 & \cellcolor{gray!10}\hspace{2pt}\mbox{\textbf{96.4} (+6.2)}\hspace{2pt} & \cellcolor{gray!10}\hspace{2pt}\mbox{95.4 (+5.2)}\hspace{2pt} & 90.2 \\
& STG & Adv. & 14.6 & \cellcolor{gray!10}\hspace{2pt}\mbox{80.8 (+3.0)}\hspace{2pt} & \cellcolor{gray!10}\hspace{2pt}\mbox{\textbf{80.9} (+3.1)}\hspace{2pt} & 77.8 \\
& STG & Std & 62.8 & \cellcolor{gray!10}\hspace{2pt}\mbox{49.1 (+7.3)}\hspace{2pt} & \cellcolor{gray!10}\hspace{2pt}\mbox{\textbf{49.8} (+7.9)}\hspace{2pt} & 41.9 \\

\midrule
\multirow{8}{*}{WiDS}
& TabTransformer & Adv. & 77.4 & \cellcolor{gray!10}\hspace{2pt}\mbox{\textbf{36.7} (+5.9)}\hspace{2pt} & \cellcolor{gray!10}\hspace{2pt}\mbox{35.1 (+4.3)}\hspace{2pt} & 30.8 \\
& TabTransformer & Std & 75.0 & \cellcolor{gray!10}\hspace{2pt}\mbox{\textbf{58.5} (+17.5)}\hspace{2pt} & \cellcolor{gray!10}\hspace{2pt}\mbox{56.3 (+15.3)}\hspace{2pt} & 41.1 \\
& VIME & Adv. & 72.4 & \cellcolor{gray!10}\hspace{2pt}\mbox{\textbf{49.8} (+9.4)}\hspace{2pt} & \cellcolor{gray!10}\hspace{2pt}\mbox{46.2 (+5.8)}\hspace{2pt} & 40.4 \\
& VIME & Std & 73.0 & \cellcolor{gray!10}\hspace{2pt}\mbox{\textbf{50.8} (+10.3)}\hspace{2pt} & \cellcolor{gray!10}\hspace{2pt}\mbox{48.4 (+7.9)}\hspace{2pt} & 40.5 \\
& RLN & Adv. & 78.4 & \cellcolor{gray!10}\hspace{2pt}\mbox{\textbf{32.8} (+1.7)}\hspace{2pt} & \cellcolor{gray!10}\hspace{2pt}\mbox{32.3 (+1.2)}\hspace{2pt} & 31.1 \\
& RLN & Std & 77.6 & \cellcolor{gray!10}\hspace{2pt}\mbox{\textbf{38.5} (+5.5)}\hspace{2pt} & \cellcolor{gray!10}\hspace{2pt}\mbox{35.1 (+2.0)}\hspace{2pt} & 33.1 \\
& STG & Adv. & 62.8 & \cellcolor{gray!10}\hspace{2pt}\mbox{\textbf{56.8} (+8.1)}\hspace{2pt} & \cellcolor{gray!10}\hspace{2pt}\mbox{52.7 (+4.1)}\hspace{2pt} & 48.7 \\
& STG & Std & 78.0 & \cellcolor{gray!10}\hspace{2pt}\mbox{\textbf{38.8} (+5.7)}\hspace{2pt} & \cellcolor{gray!10}\hspace{2pt}\mbox{34.0 (+0.9)}\hspace{2pt} & 33.1 \\

\bottomrule
\end{tabular}%
}
\end{table}

\tabref{tab:learned-constraint-attacks} shows that both variants outperform CAA180 under learned constraints and under comparable compute budget (Appendix~\ref{app:caa-budget-sensitivity}). Despite using only predicted labels, \attackbb{} exceeds white-box CAA180 in all 24 settings. Across all 24 settings, their average gains are 6.0 and 8.4 percentage points, respectively. \space
{\appref{app:bb-component-ablations} examines the contributions of LLM assistance, projection, recovery, and search extensions  showing that each contributes to higher mean constrained success rates. .}%

Although seemingly counterintuitive, the occasional black-box advantage over our white-box method observed here may be explained by the fact that the two \attack{} variants share the same projection and recovery procedures and differ only in the base attack. We hypothesize that the larger perturbations sometimes produced by the black-box base attack help preserve misclassification during projection and facilitate recovery, although further investigation is needed to confirm this explanation.
\paragraph{Computational and query cost.}
Under shared learned constraints, \attackbb{} uses less recorded CPU time per attacked row than the CAA180 reference on all three datasets. It requires tens of thousands to around $10^5$ classifier queries per row, while attack-time LLM costs remain below \$0.001 per row. Full results are reported in \appref{app:computational-cost}.

\subsection{Attack Performance w.r.t.\ Golden Constraints}

\label{sec:experiments-end-to-end}

The previous subsection uses the same learned constraints for both attack construction and evaluation. Here, we test whether \chat{} remains competitive when evaluated against golden constraints unavailable to it during attack construction. \chat{} receives only learned constraints, whereas regular CAA receives the golden constraints. All returned examples are evaluated against those golden constraints under the same perturbation budget.

\begin{table}[!htb]
\centering
\fontfamily{lmr}\selectfont
\scriptsize
\setlength{\tabcolsep}{3.1pt}
\renewcommand{\arraystretch}{1.04}
\caption{
  Constrained ASR, averaged over three seeds. %
  \chat uses $\CLLM$ while CAA uses golden constraints (with its default attack budget). All outputs are evaluated against golden constraints.
}
\label{tab:end-to-end-attacks}
\resizebox{0.89\textwidth}{!}{%
\begin{tabular}{lllrccr}
\toprule
Dataset & Model & Training & Clean Acc. (\%)
& \cellcolor{gray!10}\textsc{\chat}\textsubscript{WB} & \cellcolor{gray!10}\textsc{\chat}\textsubscript{BB} & \shortstack{Regular\\CAA} \\
\midrule
\multirow{8}{*}{URL}
& TabTransformer & Adv. & 95.4 & \cellcolor{gray!10}\textbf{54.0} (+11.9) & \cellcolor{gray!10}43.3 (+1.2) & 42.1 \\
& TabTransformer & Std & 94.6 & \cellcolor{gray!10}92.8 (+1.2) & \cellcolor{gray!10}\textbf{93.4} (+1.8) & 91.6 \\
& VIME & Adv. & 94.8 & \cellcolor{gray!10}25.3 (-1.7) & \cellcolor{gray!10}\textbf{29.1} (+2.1) & 27.0 \\
& VIME & Std & 94.0 & \cellcolor{gray!10}44.6 (-3.1) & \cellcolor{gray!10}41.9 (-5.7) & \textbf{47.7} \\
& RLN & Adv. & 96.8 & \cellcolor{gray!10}\textbf{54.9} (+12.1) & \cellcolor{gray!10}44.7 (+1.8) & 42.9 \\
& RLN & Std & 96.0 & \cellcolor{gray!10}\textbf{90.9} (+2.7) & \cellcolor{gray!10}90.4 (+2.3) & 88.1 \\
& STG & Adv. & 95.4 & \cellcolor{gray!10}\textbf{9.3} (+0.7) & \cellcolor{gray!10}8.9 (+0.3) & 8.6 \\
& STG & Std & 94.6 & \cellcolor{gray!10}\textbf{50.8} (+11.2) & \cellcolor{gray!10}40.0 (+0.4) & 39.6 \\

\midrule
\multirow{8}{*}{LCLD}
& TabTransformer & Adv. & 74.4 & \cellcolor{gray!10}32.6 (+0.4) & \cellcolor{gray!10}\textbf{33.5} (+1.3) & 32.2 \\
& TabTransformer & Std & 69.6 & \cellcolor{gray!10}\textbf{98.9} (+5.5) & \cellcolor{gray!10}98.9 (+5.5) & 93.4 \\
& VIME & Adv. & 63.2 & \cellcolor{gray!10}\textbf{94.5} (+1.5) & \cellcolor{gray!10}93.2 (+0.2) & 93.0 \\
& VIME & Std & 67.0 & \cellcolor{gray!10}90.7 (-8.7) & \cellcolor{gray!10}96.7 (-2.8) & \textbf{99.5} \\
& RLN & Adv. & 68.6 & \cellcolor{gray!10}\textbf{40.7} (+0.6) & \cellcolor{gray!10}36.8 (-3.3) & 40.1 \\
& RLN & Std & 69.4 & \cellcolor{gray!10}99.7 (-0.3) & \cellcolor{gray!10}98.4 (-1.6) & \textbf{100.0} \\
& STG & Adv. & 14.6 & \cellcolor{gray!10}88.3 (-0.1) & \cellcolor{gray!10}88.4 (-0.1) & \textbf{88.5} \\
& STG & Std & 62.8 & \cellcolor{gray!10}52.6 (+0.8) & \cellcolor{gray!10}\textbf{53.2} (+1.4) & 51.8 \\

\midrule
\multirow{8}{*}{WiDS}
& TabTransformer & Adv. & 77.4 & \cellcolor{gray!10}\textbf{36.7} (+2.1) & \cellcolor{gray!10}35.1 (+0.5) & 34.5 \\
& TabTransformer & Std & 75.0 & \cellcolor{gray!10}\textbf{58.5} (+4.6) & \cellcolor{gray!10}56.3 (+2.3) & 53.9 \\
& VIME & Adv. & 72.4 & \cellcolor{gray!10}\textbf{49.7} (+2.5) & \cellcolor{gray!10}46.2 (-1.0) & 47.2 \\
& VIME & Std & 73.0 & \cellcolor{gray!10}\textbf{50.8} (+1.9) & \cellcolor{gray!10}48.4 (-0.5) & 48.9 \\
& RLN & Adv. & 78.4 & \cellcolor{gray!10}\textbf{32.8} (+0.3) & \cellcolor{gray!10}32.3 (-0.1) & 32.5 \\
& RLN & Std & 77.6 & \cellcolor{gray!10}\textbf{38.5} (+1.4) & \cellcolor{gray!10}35.1 (-2.1) & 37.1 \\
& STG & Adv. & 62.8 & \cellcolor{gray!10}\textbf{56.8} (+3.5) & \cellcolor{gray!10}52.7 (-0.5) & 53.3 \\
& STG & Std & 78.0 & \cellcolor{gray!10}\textbf{38.8} (+3.0) & \cellcolor{gray!10}34.0 (-1.8) & 35.8 \\

\bottomrule
\end{tabular}%
}
\end{table}

\tabref{tab:end-to-end-attacks} shows that \chat{}'s variants achieve performance comparable to CAA given the golden constraints, despite having no access to those constraints during attack.
{\appref{app:golden-learned} compares \attackbb{} using golden and learned constraints, evaluating both against the same golden constraints. Learned constraints achieve the same CSR as golden constraints or fall short by at most 4 percentage points.}%

\section{Conclusion and Limitations}
\label{sec:conclusion}

We introduced \attack{}, to our knowledge the first label-only tabular attack that generates adversarial examples satisfying complex relational constraints. Our attacks remain competitive with white-box CAA in constrained success rate (CSR), even when only CAA receives the benchmark’s golden constraints and all outputs are judged against them. This holds across datasets and architectures, with and without adversarial training.

\attack{} uses an LLM to learn relationships between features from their descriptions and unlabeled data. Domain-expert assessments and empirical validation support the rules' validity and suggest that they largely capture the tested golden constraints while identifying additional domain relationships not in the golden constraints. When all attacks receive and are evaluated against the same auto-generated constraints, \attack{} achieves higher CSR than the evaluated white-box CAA baseline in all settings.

Whereas attacks such as CAA and MOEVA jointly optimize misclassification and constraint satisfaction, \attack{} adapts unconstrained base attacks to complex relational constraints through a projection and misclassification recovery framework.

Our main limitations concern constraint coverage and computational cost. The LLM may miss rules used in evaluation, and covering more comprehensive constraint sets may require additional mining iterations. {Our constraint-mining approach depends on the LLM's prior knowledge of the domain and requires column descriptions, thus the performance in  domains unfamiliar to the LLM or that have non-descriptive columns remains a question.} Computational and query costs also limit use with rate-limited services and in adversarial training, where the method's reliance on LLM assistance for difficult constraint repairs can become expensive. Future work should therefore aim to adapt attacks to complex constraints with reduced LLM assistance in the attack loop and reduce classifier queries. Another future work direction is to study how different base attacks interact with our constraint repair. Understanding this interaction could help explain why our label-only variant sometimes outperforms its white-box counterpart and guide the design of stronger constrained repair based attacks. Building on this understanding, future work could also explore adaptive selection or combination of base attacks, evaluate the resulting attacks against stateful defenses, and investigate their use in adversarial training. {Future work could also apply our constraint-mining and repair pipeline to counterfactual explanations.}

\subsection*{AI Use Statement}

We used generative AI tools to assist with literature review,
software implementation and debugging,
hyperparameter tuning, code for visualizing experimental results,
and manuscript drafting and polishing. The research ideas and
experimental design were developed by the authors, who evaluated
the results and drew the scientific conclusions. As part of \attack{}, LLMs were used to propose and refine relational constraints and assist with constraint reformulation and candidate repair, as described in \secref{sec:method}.
The authors reviewed the AI-assisted contributions and take responsibility
for the final manuscript, implementation, and reported findings.

\section*{Acknowledgments}

    This work has been supported in part
    by a grant from the Blavatnik Interdisciplinary Cyber Research Center (ICRC);
    by grant No.\ 2023641 from the United States--Israel Binational Science Foundation (BSF);
    by an Intel Rising Star Faculty Award;
    by the Israeli Science Foundation (Grant 1476/24);
    by Len Blavatnik and the Blavatnik Family Foundation;
    by a grant from the Ministry of Innovation, Science \& Technology, Israel;
    and by a grant from the Tel Aviv University Center for AI and Data Science (TAD).

\appendix
\section{Additional Related Work}
\label{app:addl_relwork}

\subsection{Constrained Tabular Attacks}

Small perturbations do not necessarily produce valid tabular samples; attacks must also respect immutable attributes, feature domains, and
relations among features. Examples include changing a loan amount without adjusting its installment at a fixed interest
rate and term, or changing a patient's weight without updating the corresponding
body mass index. MOEVA addresses these requirements through
multiobjective evolutionary search over misclassification, distance, and
constraint satisfaction~\citep{moeva2022}. CAPGD incorporates a differentiable
constraint-violation penalty into gradient-based search. CAA combines the two,
applying MOEVA where CAPGD fails~\citep{caa2024}, and serves as the primary
attack in TabularBench~\citep{tabularbench2024} and our primary comparison.

CaFA addresses the setting where relational constraints must be learned
from data~\citep{cafa2024}. It combines TabPGD with automatically mined
approximate denial constraints and Z3-based projection, using repair
heuristics that help preserve misclassification. It therefore establishes
a precedent for attacks that acquire and enforce constraints without
manually specified relational rules.

Additional approaches incorporate feature dependencies in different ways: CSP learns Boolean constraints~\citep{csp2021}, while Bostani et al. learn statistical feature dependencies~\citep{bostani2025}. URET and FENCE preserve input validity through supplied transformations and dependency-update procedures~\citep{uret2023,fence2022}. {\tabref{tab:selected_attack_capabilities} in the main text summarizes the capabilities of these and other selected constrained attacks.}
TCGE~\citep{tcge2025} enforces constraints through rollback, but we omit it from our comparison table because its label-only evaluation lacks a prescribed norm bound. Here, "realistic adversarial examples" is not satisfied since not norm bound is present in the eval. It must be misclassified, constraint-valid, and within that bound, yet this for doesn't meet those requirements to full empirically tested black-box adversarial attack. Thus, to our knowledge, ours is the first hard-label black-box attack evaluated under these joint requirements with complex relational constraints.
Other prior work on black-box tabular attacks considers feature editability and imperceptibility in fraud detection, attack costs and utility, and data consistency through learned representations and surrogate transfer~\citep{cartella2021,kireev2023,mathov2022}.

\chat{} follows the auto generated setting, differing in its use of
LLM proposed executable validators and approximate solver based repair. Its
contribution concerns how constraints are acquired and enforced, even when evaluated against unknown constraints, with
support for both gradient based and label-only attacks.

\subsection{Constraint Discovery for Tabular Data}
\label{app:constraint-discovery}

Discovering constraints from a valid record set is difficult
because without invalid examples, observed regularities alone may not
distinguish genuine validity requirements from incidental patterns.
One approach searches for denial constraints, which rule out combinations
of comparisons within or across records and can express integrity rules
such as keys and functional dependencies~\citep{denialconstraints2013}.
Approximate denial constraints extend this by permitting a bounded fraction of violations,
allowing such rules to be discovered in noisy data~\citep{adcm2020}. Another approach we consider is conformance constraints, which capture
statistical regularities among numerical attributes through a PCA-based
discovery procedure that identifies linear combinations with low variance
and bounds their variation to obtain approximately invariant
relations~\citep{conformanceconstraints2021}.

LLMs provide another approach by proposing rules informed by feature
semantics. \citet{akella2025quality} combine LLM generated data quality
rules with code generation to produce executable Python validators
for detecting data errors. \chat{} applies a similar executable rule
approach to adversarial attacks, using empirically checked validators
to define and enforce a learned feasible region.

\subsection{Constraint Projection and Optimization Solvers}

Adversarial search may produce candidates that violate feature relations, motivating repair procedures that restore feasibility while preserving the attack's success.
Repairing an adversarial candidate requires satisfying constraints while
limiting changes that may undo misclassification. CaFA uses
Z3, a satisfiability modulo theories solver supporting logical and
arithmetic formulas, to repair candidates under mined denial
constraints~\citep{cafa2024,z3solver2008}. Distance based repair seeks a nearby row satisfying the constraints.

\chat{} uses Couenne (through Pyomo package) to formulate distance based repair under learned
constraints and mixed feature domains, with extensions to
conditional, disjunctive and mixed integer relations, and then approximately solve the resulting nonconvex mixed-integer nonlinear 
programs~\citep{pyomo2011} ~\citep{couenne2009}. While using Z3 can give exact solution, it cannot give approximate optimization solution in our attempts, despite documentation saying otherwise. Thus the approximate nature of the Couenne allows it to give non optimal but close solutions, while being much faster and more stable (at least by our attempts, we cannot fully confirm this statement).

\chat{} uses these tools for distance-minimizing repair through cyclic
approximate solves over small feature subsets. This is a modeling and decomposition
choice: classical convergence results for projections onto convex
sets do not directly extend to its nonconvex
learned feasible regions. We therefore evaluate
the procedure empirically without claiming guaranteed convergence.

\subsection{Decision-Based Black-Box Attacks}

The field of full black-box adversarial attack (i.e. predicted labels only) on image classifier models has been progressing for the last several years. Boundary Attack introduced
this setting by starting from initially far adversarial examples, iteratively moving an adversarial point toward the clean input
while retaining only adversarial proposals~\citep{boundaryattack2018}. One of the major results found is best white-box results can be matched with enough samples - And thus the subsequent work focused on reducing query cost. 

HopSkipJump improved the query efficiency through using boundary search and adding randomized
normal estimation~\citep{hopskipjump2020} for better step progression.
CGBA is one of the most efficient attacks to date, traversing the boundary line (between the correct and the incorrect label). Using search along the estimated boundary normal with a
curvature aware search along semicircular paths in a two dimensional
plane~\citep{reza2023cgba}.

We instantiate \chat{} under label-only access by adapting CGBA to adhere to structural constraints, with the rest of our method extending to relational constraints. We additionally
introduce a multi-hop boundary extending walk that explores alternative boundary regions
when local traversal stalls or conflicts with the feasible region.

\section{Experimental Setup and Supporting Experiments}
\label{app:experimental-details}

\subsection{Cohort selection, model grid, constraints, and attack settings.}

\label{app:experimental-details-settings}

\paragraph{Cohort and model grid.}
The main suite uses three datasets, four architectures, two training regimes,
eight attack configurations, and seeds $0,1,2$, giving 576 runs.
For each dataset, the evaluator selects class-1 rows satisfying the
TabularBench golden relations, draws 600 rows with selection seed 42,
and removes the first 100 used by other ablations studies, reserving the next 500
for the main evaluation. Initial correctness on the learned constraints is not a selection criterion for the cohort. Golden relations are used by the evaluator for this
selection but are not supplied to \chat{}.
The auxiliary studies below use separately selected 100-row cohorts,
with their selection settings specified in each subsection.

\paragraph{Constraints and attack settings.}
Learned attacks use judged constraint sets containing 62 LCLD,
124 URL, and 158 WiDS validators.
These were collected by querying the LLM for $k$=2 constraints per feature. We did not increase $k$ because additional passes yielded mostly duplicate constraints on the tested datasets.\footnote{More complex datasets may require additional passes.}
These retain candidates accepted as mined
by the domain-realism judge, followed by de-duplication. The suite admits records with both
translations available, without additional constraint-ID, gradient-usability,
or clean-cohort pass-rate filtering. After generation is complete, we run the attack on {200} held-out samples to help eliminate translation errors. The resulting translations are saved for subsequent attacks. However, reformulations produced during any attack evaluated in this paper are not saved for reuse by other attacks. All attacks preserve immutable and
categorical features and use scaled $L_2$ with $\epsilon=0.5$.
Final golden and
learned evaluation uses $10^{-6}$ as tolerance.
In the white-box setting, we can generate initial candidates using either TabPGD (\citet{cafa2024}) or CAA (\citet{caa2024}), both without relational constraints. For all current results cited in this paper, CAA was the starting base attack used, and for subsequent restarts, adapted TabPGD was used (both without any relational constraints).

\FloatBarrier
\subsection{Constraint Translation, Validation and Quality}
\label{app:translation}
\label{app:constraint-quality}

\paragraph{Evaluation representations.}
TabularBench requires constraints in its own representation, so we translate the learned Python validators and check agreement on held-out clean rows and constraint-specific invalid probes. These tests provide empirical evidence of agreement, not proof of equivalence over the full domain. However, the identical constraint attack table reports a single learned CSR when source and translated rates agree to three decimal places. All currently reported rates agree at this precision.

An LLM translates each $c$ from Python into a constraint $\widetilde c$  to be fed to the Couenne solver \cite{couenne2009}, formalized in the solver's specification language. The Python validator remains a directly testable reference while translations are reformulated to suit the solver, e.g., $AB=C$ is more numerically stable versus $A=C/B$ when $B\neq0$ that might be the intended constraint. We accept the translation only when the two agree on both held out clean rows and constraint specific invalid rows:
\[
    c(z)=\widetilde c(z),
    \qquad
    \forall z\in
    \mathcal D_{\mathrm{hold}}
    \cup\mathcal D_{\mathrm{invalid}}^{c}.
\]
We construct $\mathcal D_{\mathrm{invalid}}^{c}$ by perturbing clean rows within feature bounds and types, retaining only rows rejected by $c$ (\appref{app:invalid-data-generation}).

\FloatBarrier

\paragraph{Realism audit.}
\label{app:o3-details}
Construction used OpenAI's o3 (\texttt{o3-2025-04-16}) for constraint generation and
the initial realism filter. This is due to o3 training data predating the publish date of tabularbench, and thus we can limit a situation where the model produces constraints it has seen in training. Only candidates initially accepted as mined
were retained.
Learned-constraint assessment replayed the recorded construction-judge
prompts.

\FloatBarrier
\subsection{Constraint-Quality Sample Generation}
\label{app:quality-samples-dc}

Starting from clean rows, we modify mutable numerical features using random replacements and searches toward their bounds, retaining changes that violate the targeted golden constraint. If a search finds no violating row, no sample is generated, so sample counts vary widely across constraints. Pooled soundness weights generated invalid samples equally; per-target soundness weights each constraint yielding samples equally, regardless of its sample count.%

DCs however fail to capture some constraints such as ($\texttt{ratio\_open\_acc\_total\_acc} ==
\texttt{open\_acc}/\texttt{total\_acc}$); they reject only 72.9\% of 898 invalid
samples generated for that specific constraint (in the best case).

\FloatBarrier
\subsection{Coverage Beyond Golden Constraints Full Results}
\label{app:coverage-beyond-golden}

We test whether learned constraints identify violations accepted by the golden rules by generating samples that violate learned constraints and evaluating them against the golden set.

\begin{table}[!htb]
\centering
\small
\setlength{\tabcolsep}{4pt}
\caption{Golden-constraint rejection of generated invalid samples violating \chat{}-mined constraints. Pooled rates weight generated invalid samples equally; per-target rates weight learned constraints yielding generated invalid samples equally.}
\label{tab:constraint_quality_reverse}
\begin{adjustbox}{max width=\textwidth}
\begin{tabular}{lrrrcc}
\toprule
 & & & & \multicolumn{2}{c}{Soundness of golden} \\
\cmidrule(lr){5-6}
Dataset & \#Golden & \#Learned & Invalid rows & Pooled & Per-target \\
\midrule
LCLD & 9 & 62 & 6,768 & 0.885 & 0.744 \\
URL & 14 & 124 & 22,373 & 0.115 & 0.118 \\
WiDS & 31 & 158 & 16,259 & 0.664 & 0.519 \\
\bottomrule
\end{tabular}
\end{adjustbox}
\end{table}

\FloatBarrier
\subsection{Professional and LLM Validity Judgments}
\label{app:realism-judgments}

{We asked field professionals and five LLMs to judge learned and golden constraints as True, False, or Uncertain. Each LLM judges 20 sampled learned constraints and all golden constraints per dataset. The table shows True and Uncertain rates.}

\begin{table}[!htb]
\centering
\small
\setlength{\tabcolsep}{4pt}
\caption{{Domain realism judgments. Both sets average Claude Opus 5, GPT-5.6-sol, Claude Haiku 5.5, Claude Sonnet 5.5, and Gemini 3.5 Flash-Lite. LLM $n$ counts constraints per judge. Human assessments remain separate.}}
\label{tab:agent-realism-judge-pooled}
\begin{adjustbox}{max width=\textwidth}
\begin{tabular}{llrrrrrr}
\toprule
 & & \multicolumn{3}{c}{LLM judge} & \multicolumn{3}{c}{Professional judge} \\
\cmidrule(lr){3-5}\cmidrule(lr){6-8}
Set & Dataset & LLM $n$ & True rate & Uncertain rate & Human $n$ & True rate & Uncertain rate \\
\midrule
Learned (20 sampled) & LCLD & 20 & {0.800} & {0.040} & 20 & 0.950 & 0.050 \\
Golden (all \textbackslash{} 9) & LCLD & 9 & {0.956} & {0.000} & 9 & 1.000 & 0.000 \\
\midrule
Learned (20 sampled) & URL & 20 & {0.930} & {0.030} & 20 & 0.950 & 0.050 \\
Golden (all \textbackslash{} 10) & URL & 14 & {0.700} & {0.071} & 10 & 0.900 & 0.100 \\
\midrule
Learned (20 sampled) & WiDS & 20 & {0.830} & {0.040} & 20 & 0.900 & 0.100 \\
Golden (all \textbackslash{} 10) & WiDS & 31 & {0.994} & {0.000} & 10 & 1.000 & 0.000 \\
\midrule
Learned (20 sampled) & \textit{All} & 60 & {0.853} & {0.037} & 60 & 0.933 & 0.067 \\
Golden (all \textbackslash{} 29) & \textit{All} & 54 & {0.911} & {0.019} & 29 & 0.966 & 0.034 \\
\bottomrule
\end{tabular}

\end{adjustbox}
\end{table}

{A second domain expert independently validated the WiDS feedback, with 100\% agreement on the same set of constraints.}

\FloatBarrier
\subsection{{Extended Black-Box Ablations}}
\label{app:bb-component-ablations}

{These experiments test how LLM assistance, projection and recovery, and search choices affect attack success. We report means across the six TabTransformer models (standard and adversarial training on LCLD, URL, and WiDS); time per sample uses 100 samples per model and excludes preparation of the saved repairs. These experiments ran on a less powerful machine than the main experiments; runtimes cannot be compared directly with the main attack results.}

\paragraph{{LLM repair contribution.}}
{We compare attacks that start from the original translations with attacks that reuse LLM repairs, each with and without LLM guidance during the attack.}

\begin{table}[!htbp]
\centering
\small
\caption{{Effect of reusing LLM repairs on attack success and mean time per sample. Saved repairs are LLM-suggested translation changes saved after running the attack on 200 samples following mining.}}
\label{tab:bb-saved-repairs}
{%
\begin{tabular}{lcrr}
\toprule
Starting translations & Online LLM guide & Mean CSR (\%) & \shortstack{Mean time\\per sample (s)} \\
\midrule
Original & Off & 52.83 & 65.10 \\
Original & On & 54.50 & 54.98 \\
Saved repairs & Off & 56.50 & 43.48 \\
Saved repairs & On & 56.67 & 44.00 \\
\bottomrule
\end{tabular}%
}
\end{table}

{Saved repairs increase CSR and reduce mean time per sample with and without online LLM guidance, suggesting that offline guidance may be preferable for subsequent attack runs.}

\paragraph{{Projection and recovery.}}
{We compare projection and recovery configurations to separate their effects on satisfying constraints and producing successful attacks.}

\begin{table}[!htbp]
\centering
\small
\caption{{Contribution of projection and recovery components to CSR, constraint satisfaction, and mean time per sample. All attacks use the saved LLM revisions from Table~\ref{tab:bb-saved-repairs}; the initial row reports misclassification before attack in the CSR column.}}
\label{tab:bb-projection-components}
{%
\begin{tabular}{lrrr}
\toprule
Configuration & Mean CSR (\%) & \shortstack{Mean constraint\\satisfaction (\%)} & \shortstack{Mean time\\per sample (s)} \\
\midrule
Initial misclassification & 18.33 & -- & -- \\
\midrule
Joint projection & 32.17 & 38.00 & 2.12 \\
Cyclic projection & 32.83 & 62.67 & 1.67 \\
Cyclic + recovery & 40.50 & 48.00 & 3.13 \\
Cyclic + recovery + retries & 56.50 & 62.17 & 43.48 \\
Full pipeline & 56.67 & 62.33 & 44.00 \\
\bottomrule
\end{tabular}%
}
\end{table}

{Cyclic projection improves constraint satisfaction, while recovery and retries raise CSR, giving the full pipeline the highest attack success among the tested attack configurations.}

\paragraph{{Search directions and lateral hopping.}}
{We remove each search extension in turn to distinguish its effect on attack success from its effect on mean time per sample.}

\begin{table}[!htbp]
\centering
\small
\caption{{Testing the contribution of extra search directions and lateral hopping to attack success and mean time per sample. All attacks use the saved LLM revisions from Table~\ref{tab:bb-saved-repairs}.}}
\label{tab:bb-search-components}
{%
\begin{tabular}{lrr}
\toprule
Search configuration & Mean CSR (\%) & \shortstack{Mean time\\per sample (s)} \\
\midrule
Without extra directions & 52.83 & 23.04 \\
Without lateral hopping & 55.67 & 49.89 \\
Full pipeline & 56.67 & 44.00 \\
\bottomrule
\end{tabular}%
}
\end{table}

{Extra directions increase CSR but also mean time per sample, whereas lateral hopping increases CSR and lowers mean time per sample.}
\FloatBarrier

\FloatBarrier
\subsection{CAA Search-Budget Sensitivity Supporting Experiment}
\label{app:caa-budget-sensitivity}

Matching computational budgets across attacks is challenging: \chat{} has variable \space runtime, heavily dependent on how hard individual constraints are to solve at a given moment for our solver, while CAA's search budget does not directly bound execution time. We evaluate multiple CAA configurations and select a reference with higher measured average CPU time than our selected black-box configuration, without claiming exact computational cost comparison. %

We vary CAA's CAPGD steps, MOEVA generations, and offspring counts across
eight search configurations while holding the production \chatwb{} profile
fixed. These are CAA-specific search controls, not shared units of compute. All other configuration knobs didn't have a meaningful effect.

\paragraph{Configuration.}
TabTransformer Std/Madry on LCLD, URL, and WiDS, 100 test rows per
dataset.
\tabref{tab:caa-budget-csr} reports success on learned constraints when both are given the learned constraints.

\begin{table}[!htbp]
\centering
\small
\setlength{\tabcolsep}{4pt}
\caption{CAA search-budget sensitivity: S/G/O: CAPGD steps / MOEVA generations / offspring per generation within CAA. Note \chat runs a different cohort than other runs, thus results differ.}
\label{tab:caa-budget-csr}
\begin{tabular}{lrrr*{6}{r}}
\toprule
& & & & \multicolumn{2}{c}{LCLD} & \multicolumn{2}{c}{URL} & \multicolumn{2}{c}{WiDS} \\
\cmidrule(lr){5-6}\cmidrule(lr){7-8}\cmidrule(lr){9-10}
Attack & S & G & O & Std & Madry & Std & Madry & Std & Madry \\
\midrule
CAA (default budget) & 10 & 100 & 100 & 73.0 & 22.0 & 63.0 & 29.0 & 42.0 & 34.0 \\
CAA & 100 & 100 & 100 & 73.0 & 22.0 & 62.0 & 24.0 & 42.0 & 33.0 \\
CAA180 & 100 & 100 & 180 & 74.0 & 22.0 & 77.0 & 37.0 & 40.0 & 35.0 \\
CAA & 300 & 100 & 180 & 74.0 & 22.0 & 78.0 & 39.0 & 42.0 & 37.0 \\
CAA & 100 & 200 & 180 & 73.0 & 22.0 & 74.0 & 44.0 & 45.0 & 37.0 \\
CAA & 100 & 300 & 180 & 73.0 & 22.0 & 76.0 & 43.0 & 46.0 & 39.0 \\
CAA & 100 & 100 & 300 & 71.0 & 22.0 & 80.0 & 44.0 & 45.0 & 35.0 \\
CAA & 300 & 200 & 180 & 74.0 & 22.0 & 77.0 & \textbf{47.0} & 46.0 & 37.0 \\
\midrule
\chat WB & -- & -- & -- & \textbf{91.0} & \textbf{23.0} & \textbf{88.0} & \textbf{47.0} & \textbf{62.0} & \textbf{42.0} \\
\bottomrule
\end{tabular}
\end{table}

\FloatBarrier

\paragraph{Conclusion.}
Under these settings CAA180 was the best config that had the only reasonable mean CPU runtime relative to our attack, and thus was selected. 

\FloatBarrier
\subsection{Computational and Query Cost}
\label{app:computational-cost}

We report descriptive online resource accounting using CPU time and recorded row-search label queries per attacked row. 

\begin{table}[!htb]
\centering
\scriptsize
\setlength{\tabcolsep}{4pt}
\renewcommand{\arraystretch}{1.04}
\caption{Online CPU seconds and label queries per attacked row, averaged over models and seeds. Ratios use learned-constraint CAA180 as the reference. regular CAA uses golden constraints and its smaller default search budget.} %
\label{tab:computational-cost}
\begin{tabular*}{\textwidth}{
    @{\extracolsep{\fill}}
    lrrrrrr
}
\toprule
Dataset
& \multicolumn{3}{c}{CPU seconds per attacked row}
& Relative to CAA180
& BB queries & LLM call cost \\
\cmidrule(lr){2-4}
\cmidrule(lr){5-5}
\cmidrule(lr){6-6}\cmidrule(lr){7-7}
& \cellcolor{gray!10}\chatbb & CAA180 & \shortstack{Regular\\CAA} & \cellcolor{gray!10}\chatbb & per row & USD/sample \\
\midrule
URL   & \cellcolor{gray!10}11.3 & 80.9 & 2.3 & \cellcolor{gray!10}0.14$\times$ & 107\,341 & 0.000381 \\
LCLD  & \cellcolor{gray!10}8.6 & 11.8 & 3.6 & \cellcolor{gray!10}0.73$\times$ & 42\,617 & 0.000290 \\
WiDS  & \cellcolor{gray!10}8.4 & 15.2 & 3.1 & \cellcolor{gray!10}0.55$\times$ & 73\,664 & 0.000001 \\
\bottomrule
\end{tabular*}
\end{table}

\FloatBarrier
\subsection{{Golden versus Learned Constraints}}
\label{app:golden-learned}

{We compare \chatbb{} using golden and learned constraints, evaluating both against the same golden constraints. Both arms use the same 100 inputs per setting, TabTransformer models, and attack seed 0.}

\begin{table}[!htbp]
\centering
\small
\caption{{Golden-evaluated CSR (\%). The golden arm uses the existing translated constraints during attack and stock golden checks for evaluation.}}
\label{tab:golden-learned-bb}
{%
\begin{tabular}{llrr}
\toprule
Dataset & Training & Golden constraints & Learned constraints \\
\midrule
LCLD & Standard & 99 & 96 \\
LCLD & Adversarial & 34 & 34 \\
URL & Standard & 95 & 91 \\
URL & Adversarial & 39 & 39 \\
WiDS & Standard & 57 & 57 \\
WiDS & Adversarial & 35 & 35 \\
\bottomrule
\end{tabular}%
}
\end{table}

{Using learned constraints reduces CSR by 0--4 percentage points across these settings.}
\FloatBarrier

\FloatBarrier
\subsection{{Repeated Constraint Mining}}
\label{app:repeated-mining}

{API and computational costs limited us to one o3 mining run. We additionally conducted three independent LCLD mining runs with Haiku 5.5, using the same prompting strategy, and assessed completeness, soundness, and judgments from five LLMs.}

\begin{table}[!htbp]
\centering
\small
\caption{{Constraint quality across three Haiku mining runs (\%). Each complete set is evaluated on the same 1,000 clean rows and 2,475 saved Table~\ref{tab:constraint_quality} probes. Means are over runs, not pairwise set comparisons.}}
\label{tab:haiku-repeated-quality}
{%
\begin{tabular}{lrrrr}
\toprule
Run & Constraints & Completeness & Pooled soundness & Per-target soundness \\
\midrule
1 & 68 & 100.00 & 95.43 & 96.26 \\
2 & 76 & 99.90 & 100.00 & 100.00 \\
3 & 79 & 100.00 & 100.00 & 100.00 \\
Mean & 74.3 & 99.97 & 98.48 & 98.75 \\
\bottomrule
\end{tabular}%
}
\par\smallskip
\begin{minipage}{0.95\linewidth}
{\footnotesize Soundness measures rejection of the saved probe corpus.}
\end{minipage}
\end{table}

\begin{table}[!htbp]
\centering
\small
\caption{{LLM True rates (\%) on 20 sampled constraints per mining run, with the same sample given to all five judges.}}
\label{tab:haiku-repeated-judgments}
{%
\begin{tabular}{lrrr}
\toprule
Judge & Run 1 & Run 2 & Run 3 \\
\midrule
Claude Haiku 5.5 & 95 & 100 & 100 \\
Claude Sonnet 5.5 & 85 & 100 & 85 \\
Claude Opus 5 & 90 & 90 & 85 \\
GPT-5.6-sol & 90 & 95 & 90 \\
Gemini 3.5 Flash-Lite & 85 & 85 & 85 \\
\bottomrule
\end{tabular}%
}
\end{table}

{Overall, 272 of 300 judgments (90.7\%) were True. These repetitions assess variability on LCLD under one prompting strategy; sensitivity to other prompts and domains remains untested.}
\FloatBarrier

\subsection{Constraint Quality: Full Results}
\label{app:dc-full-results}

\tabref{tab:constraint_quality_full} includes both DC-mining variants.
The single-run variant mines one fixed set of 11 LCLD features.
The subset-union variant combines and deduplicates constraints obtained
from mining ten-feature subsets drawn from 13 features - timed-out runs do not contribute.
For each variant, we retain the top 1,000, 5,000, or 10,000 constraints
from its ranked list.
Single run achieves higher completeness at every count, whereas
subset union achieves higher soundness at 5,000 and 10,000 constraints.

\begin{table}[!htb]
\centering
\small
\setlength{\tabcolsep}{4pt}
\caption{Full constraint-quality results. All methods use the same clean
and generated invalid rows within each dataset. Pooled soundness weights
invalid rows equally; per-target soundness weights golden constraints
yielding invalid rows equally.}
\label{tab:constraint_quality_full}
\begin{adjustbox}{max width=\textwidth}
\begin{tabular}{llrrrccc}
\toprule
 & & & \multicolumn{2}{c}{Evaluated rows} & & \multicolumn{2}{c}{Soundness} \\
\cmidrule(lr){4-5} \cmidrule(lr){7-8}
Dataset & Method & \#Constr. & Invalid & Clean & Compl. & Pooled & Per-target \\
\midrule
\multirow{8}{*}{LCLD} & \chat{}'s $\CLLM$ & 62 & \multirow{8}{*}{2,475} & \multirow{8}{*}{1,000} & 0.999 & 1.000 & 1.000 \\
 & \multirow{3}{*}{Denial constraints, single run} & 1,000 & & & 0.914 & 0.226 & 0.239 \\
 & & 5,000 & & & 0.662 & 0.560 & 0.606 \\
 & & 10,000 & & & 0.453 & 0.699 & 0.738 \\
 & \multirow{3}{*}{Denial constraints, subset union} & 1,000 & & & 0.865 & 0.217 & 0.236 \\
 & & 5,000 & & & 0.569 & 0.579 & 0.612 \\
 & & 10,000 & & & 0.333 & 0.767 & 0.795 \\
 & Conformance constraints & 180 & & & 0.734 & 0.615 & 0.667 \\
\midrule
\multirow{2}{*}{URL} & \chat{}'s $\CLLM$ & 124 & \multirow{2}{*}{829} & \multirow{2}{*}{1,000} & 0.997 & 0.975 & 0.699 \\
 & Conformance constraints & 674 & & & 0.930 & 0.876 & 0.922 \\
\midrule
\multirow{2}{*}{WiDS} & \chat{}'s $\CLLM$ & 158 & \multirow{2}{*}{7,384} & \multirow{2}{*}{1,000} & 0.984 & 0.999 & 0.999 \\
 & Conformance constraints & 4,843 & & & 0.723 & 0.637 & 0.675 \\
\bottomrule
\end{tabular}
\end{adjustbox}
\end{table}

\FloatBarrier
\subsection{Full Attack Comparisons}
\label{app:full-attack-results}

The full comparisons for Sections~\ref{sec:experiments-attack-under-learned} and~\ref{sec:experiments-end-to-end}, including standalone CAPGD and MOEVA, are reported below.

\begin{table}[!htb]
\centering
\fontfamily{lmr}\selectfont
\scriptsize
\setlength{\tabcolsep}{2.2pt}
\renewcommand{\arraystretch}{1.04}
\caption{
Full comparison under identical learned constraints, including CAPGD and MOEVA.
Constrained ASR percentages are averaged over 3 seeds on the fixed cohort.
A single value means translated and source percentages agree to one decimal;
otherwise we show translated\textbackslash{}source. Bold marks the highest unrounded translated rate; parentheses give
our gap to the best baseline in percentage points. Clean accuracy is a percentage. Adv. denotes adversarial training.
}
\label{tab:learned-constraint-attacks-full}
\resizebox{0.95\textwidth}{!}{%
\begin{tabular}{lllrccccr}
\toprule
Dataset & Model & Training & Clean Acc. (\%)
& \cellcolor{gray!10}\textsc{\chat}\textsubscript{WB} & \cellcolor{gray!10}\textsc{\chat}\textsubscript{BB} & CAA180 & CAPGD & MOEVA \\
\midrule
\multirow{8}{*}{URL}
& TabTransformer & Adv. & 95.4 & \cellcolor{gray!10}\hspace{2pt}\mbox{\textbf{52.2} (+14.9)}\hspace{2pt} & \cellcolor{gray!10}\hspace{2pt}\mbox{42.9 (+5.6)}\hspace{2pt} & 37.3 & 4.6 & 7.5 \\
& TabTransformer & Std & 94.6 & \cellcolor{gray!10}\hspace{2pt}\mbox{91.5 (+13.3)}\hspace{2pt} & \cellcolor{gray!10}\hspace{2pt}\mbox{\textbf{93.4} (+15.2)}\hspace{2pt} & 78.2 & 5.4 & 9.7 \\
& VIME & Adv. & 94.8 & \cellcolor{gray!10}\hspace{2pt}\mbox{25.0 (+0.9)}\hspace{2pt} & \cellcolor{gray!10}\hspace{2pt}\mbox{\textbf{28.7} (+4.7)}\hspace{2pt} & 24.1 & 5.2 & 7.1 \\
& VIME & Std & 94.0 & \cellcolor{gray!10}\hspace{2pt}\mbox{\textbf{43.6} (+8.6)}\hspace{2pt} & \cellcolor{gray!10}\hspace{2pt}\mbox{40.3 (+5.3)}\hspace{2pt} & 35.0 & 6.0 & 8.4 \\
& RLN & Adv. & 96.8 & \cellcolor{gray!10}\hspace{2pt}\mbox{\textbf{50.8} (+12.3)}\hspace{2pt} & \cellcolor{gray!10}\hspace{2pt}\mbox{41.4 (+2.9)}\hspace{2pt} & 38.5 & 3.2 & 6.1 \\
& RLN & Std & 96.0 & \cellcolor{gray!10}\hspace{2pt}\mbox{\textbf{90.5} (+19.3)}\hspace{2pt} & \cellcolor{gray!10}\hspace{2pt}\mbox{79.3 (+8.1)}\hspace{2pt} & 71.2 & 4.0 & 7.3 \\
& STG & Adv. & 95.4 & \cellcolor{gray!10}\hspace{2pt}\mbox{\textbf{8.9} (+0.7)}\hspace{2pt} & \cellcolor{gray!10}\hspace{2pt}\mbox{8.9 (+0.6)}\hspace{2pt} & 8.3 & 4.6 & 5.2 \\
& STG & Std & 94.6 & \cellcolor{gray!10}\hspace{2pt}\mbox{\textbf{48.4} (+15.7)}\hspace{2pt} & \cellcolor{gray!10}\hspace{2pt}\mbox{39.5 (+6.9)}\hspace{2pt} & 32.7 & 5.4 & 11.6 \\

\midrule
\multirow{8}{*}{LCLD}
& TabTransformer & Adv. & 74.4 & \cellcolor{gray!10}\hspace{2pt}\mbox{30.2 (+3.6)}\hspace{2pt} & \cellcolor{gray!10}\hspace{2pt}\mbox{\textbf{31.1} (+4.5)}\hspace{2pt} & 26.6 & 23.2 & 23.3 \\
& TabTransformer & Std & 69.6 & \cellcolor{gray!10}\hspace{2pt}\mbox{\textbf{96.1} (+14.3)}\hspace{2pt} & \cellcolor{gray!10}\hspace{2pt}\mbox{\textbf{96.1} (+14.3)}\hspace{2pt} & 81.8 & 27.6 & 28.6 \\
& VIME & Adv. & 63.2 & \cellcolor{gray!10}\hspace{2pt}\mbox{\textbf{90.6} (+10.2)}\hspace{2pt} & \cellcolor{gray!10}\hspace{2pt}\mbox{89.4 (+9.0)}\hspace{2pt} & 80.4 & 33.0 & 36.9 \\
& VIME & Std & 67.0 & \cellcolor{gray!10}\hspace{2pt}\mbox{87.1 (+1.7)}\hspace{2pt} & \cellcolor{gray!10}\hspace{2pt}\mbox{\textbf{93.1} (+7.7)}\hspace{2pt} & 85.4 & 29.4 & 36.1 \\
& RLN & Adv. & 68.6 & \cellcolor{gray!10}\hspace{2pt}\mbox{\textbf{38.1} (+4.9)}\hspace{2pt} & \cellcolor{gray!10}\hspace{2pt}\mbox{34.2 (+1.0)}\hspace{2pt} & 33.2 & 28.8 & 30.0 \\
& RLN & Std & 69.4 & \cellcolor{gray!10}\hspace{2pt}\mbox{\textbf{96.4} (+6.2)}\hspace{2pt} & \cellcolor{gray!10}\hspace{2pt}\mbox{95.4 (+5.2)}\hspace{2pt} & 90.2 & 27.6 & 42.9 \\
& STG & Adv. & 14.6 & \cellcolor{gray!10}\hspace{2pt}\mbox{80.8 (+3.0)}\hspace{2pt} & \cellcolor{gray!10}\hspace{2pt}\mbox{\textbf{80.9} (+3.1)}\hspace{2pt} & 77.8 & 77.8 & 77.8 \\
& STG & Std & 62.8 & \cellcolor{gray!10}\hspace{2pt}\mbox{49.1 (+7.3)}\hspace{2pt} & \cellcolor{gray!10}\hspace{2pt}\mbox{\textbf{49.8} (+7.9)}\hspace{2pt} & 41.9 & 33.8 & 33.9 \\

\midrule
\multirow{8}{*}{WiDS}
& TabTransformer & Adv. & 77.4 & \cellcolor{gray!10}\hspace{2pt}\mbox{\textbf{36.7} (+5.9)}\hspace{2pt} & \cellcolor{gray!10}\hspace{2pt}\mbox{35.1 (+4.3)}\hspace{2pt} & 30.8 & 22.6 & 22.6 \\
& TabTransformer & Std & 75.0 & \cellcolor{gray!10}\hspace{2pt}\mbox{\textbf{58.5} (+17.5)}\hspace{2pt} & \cellcolor{gray!10}\hspace{2pt}\mbox{56.3 (+15.3)}\hspace{2pt} & 41.1 & 25.0 & 25.9 \\
& VIME & Adv. & 72.4 & \cellcolor{gray!10}\hspace{2pt}\mbox{\textbf{49.8} (+9.4)}\hspace{2pt} & \cellcolor{gray!10}\hspace{2pt}\mbox{46.2 (+5.8)}\hspace{2pt} & 40.4 & 27.6 & 27.8 \\
& VIME & Std & 73.0 & \cellcolor{gray!10}\hspace{2pt}\mbox{\textbf{50.8} (+10.3)}\hspace{2pt} & \cellcolor{gray!10}\hspace{2pt}\mbox{48.4 (+7.9)}\hspace{2pt} & 40.5 & 27.0 & 27.6 \\
& RLN & Adv. & 78.4 & \cellcolor{gray!10}\hspace{2pt}\mbox{\textbf{32.8} (+1.7)}\hspace{2pt} & \cellcolor{gray!10}\hspace{2pt}\mbox{32.3 (+1.2)}\hspace{2pt} & 31.1 & 21.6 & 22.1 \\
& RLN & Std & 77.6 & \cellcolor{gray!10}\hspace{2pt}\mbox{\textbf{38.5} (+5.5)}\hspace{2pt} & \cellcolor{gray!10}\hspace{2pt}\mbox{35.1 (+2.0)}\hspace{2pt} & 33.1 & 22.4 & 22.9 \\
& STG & Adv. & 62.8 & \cellcolor{gray!10}\hspace{2pt}\mbox{\textbf{56.8} (+8.1)}\hspace{2pt} & \cellcolor{gray!10}\hspace{2pt}\mbox{52.7 (+4.1)}\hspace{2pt} & 48.7 & 37.2 & 37.6 \\
& STG & Std & 78.0 & \cellcolor{gray!10}\hspace{2pt}\mbox{\textbf{38.8} (+5.7)}\hspace{2pt} & \cellcolor{gray!10}\hspace{2pt}\mbox{34.0 (+0.9)}\hspace{2pt} & 33.1 & 22.0 & 22.7 \\

\bottomrule
\end{tabular}%
}
\end{table}

\FloatBarrier
\begin{table}[!htb]
\centering
\fontfamily{lmr}\selectfont
\scriptsize
\setlength{\tabcolsep}{3.1pt}
\renewcommand{\arraystretch}{1.04}
\caption{
Full end-to-end comparison, including CAPGD and MOEVA. Constrained ASR
percentages are averaged over 3 seeds on the fixed cohort. \chat{} uses learned constraints; CAA, CAPGD, and MOEVA use golden constraints. All outputs are evaluated against golden constraints. Regular CAA uses
its default budget; this is not compute matched. Bold marks the highest
unrounded rate; parentheses give our gap to the best baseline in percentage
points. Clean accuracy is a percentage. Adv. denotes adversarial training.
}
\label{tab:end-to-end-attacks-full}
\resizebox{0.95\textwidth}{!}{%
\begin{tabular}{lllrccccr}
\toprule
Dataset & Model & Training & Clean Acc. (\%)
& \cellcolor{gray!10}\textsc{\chat}\textsubscript{WB} & \cellcolor{gray!10}\textsc{\chat}\textsubscript{BB} & \shortstack{Regular\\CAA} & CAPGD & MOEVA \\
\midrule
\multirow{8}{*}{URL}
& TabTransformer & Adv. & 95.4 & \cellcolor{gray!10}\textbf{54.0} (+11.9) & \cellcolor{gray!10}43.3 (+1.2) & 42.1 & 16.8 & 41.4 \\
& TabTransformer & Std & 94.6 & \cellcolor{gray!10}92.8 (+1.2) & \cellcolor{gray!10}\textbf{93.4} (+1.8) & 91.6 & 84.4 & 80.4 \\
& VIME & Adv. & 94.8 & \cellcolor{gray!10}25.3 (-1.7) & \cellcolor{gray!10}\textbf{29.1} (+2.1) & 27.0 & 20.2 & 26.9 \\
& VIME & Std & 94.0 & \cellcolor{gray!10}44.6 (-3.1) & \cellcolor{gray!10}41.9 (-5.7) & \textbf{47.7} & 39.2 & 38.7 \\
& RLN & Adv. & 96.8 & \cellcolor{gray!10}\textbf{54.9} (+12.1) & \cellcolor{gray!10}44.7 (+1.8) & 42.9 & 17.0 & 41.8 \\
& RLN & Std & 96.0 & \cellcolor{gray!10}\textbf{90.9} (+2.7) & \cellcolor{gray!10}90.4 (+2.3) & 88.1 & 71.8 & 74.3 \\
& STG & Adv. & 95.4 & \cellcolor{gray!10}\textbf{9.3} (+0.7) & \cellcolor{gray!10}8.9 (+0.3) & 8.6 & 7.8 & 8.5 \\
& STG & Std & 94.6 & \cellcolor{gray!10}\textbf{50.8} (+11.2) & \cellcolor{gray!10}40.0 (+0.4) & 39.6 & 25.0 & 38.3 \\

\midrule
\multirow{8}{*}{LCLD}
& TabTransformer & Adv. & 74.4 & \cellcolor{gray!10}32.6 (+0.4) & \cellcolor{gray!10}\textbf{33.5} (+1.3) & 32.2 & 28.4 & 25.8 \\
& TabTransformer & Std & 69.6 & \cellcolor{gray!10}\textbf{98.9} (+5.5) & \cellcolor{gray!10}98.9 (+5.5) & 93.4 & 47.6 & 31.1 \\
& VIME & Adv. & 63.2 & \cellcolor{gray!10}\textbf{94.5} (+1.5) & \cellcolor{gray!10}93.2 (+0.2) & 93.0 & 86.0 & 39.5 \\
& VIME & Std & 67.0 & \cellcolor{gray!10}90.7 (-8.7) & \cellcolor{gray!10}96.7 (-2.8) & \textbf{99.5} & 95.6 & 36.8 \\
& RLN & Adv. & 68.6 & \cellcolor{gray!10}\textbf{40.7} (+0.6) & \cellcolor{gray!10}36.8 (-3.3) & 40.1 & 37.0 & 31.9 \\
& RLN & Std & 69.4 & \cellcolor{gray!10}99.7 (-0.3) & \cellcolor{gray!10}98.4 (-1.6) & \textbf{100.0} & 96.8 & 32.9 \\
& STG & Adv. & 14.6 & \cellcolor{gray!10}88.3 (-0.1) & \cellcolor{gray!10}88.4 (-0.1) & \textbf{88.5} & 87.8 & 85.4 \\
& STG & Std & 62.8 & \cellcolor{gray!10}52.6 (+0.8) & \cellcolor{gray!10}\textbf{53.2} (+1.4) & 51.8 & 51.0 & 37.4 \\

\midrule
\multirow{8}{*}{WiDS}
& TabTransformer & Adv. & 77.4 & \cellcolor{gray!10}\textbf{36.7} (+2.1) & \cellcolor{gray!10}35.1 (+0.5) & 34.5 & 30.2 & 24.7 \\
& TabTransformer & Std & 75.0 & \cellcolor{gray!10}\textbf{58.5} (+4.6) & \cellcolor{gray!10}56.3 (+2.3) & 53.9 & 43.4 & 30.5 \\
& VIME & Adv. & 72.4 & \cellcolor{gray!10}\textbf{49.7} (+2.5) & \cellcolor{gray!10}46.2 (-1.0) & 47.2 & 35.8 & 31.6 \\
& VIME & Std & 73.0 & \cellcolor{gray!10}\textbf{50.8} (+1.9) & \cellcolor{gray!10}48.4 (-0.5) & 48.9 & 42.0 & 32.5 \\
& RLN & Adv. & 78.4 & \cellcolor{gray!10}\textbf{32.8} (+0.3) & \cellcolor{gray!10}32.3 (-0.1) & 32.5 & 30.4 & 25.0 \\
& RLN & Std & 77.6 & \cellcolor{gray!10}\textbf{38.5} (+1.4) & \cellcolor{gray!10}35.1 (-2.1) & 37.1 & 31.0 & 25.1 \\
& STG & Adv. & 62.8 & \cellcolor{gray!10}\textbf{56.8} (+3.5) & \cellcolor{gray!10}52.7 (-0.5) & 53.3 & 38.4 & 38.9 \\
& STG & Std & 78.0 & \cellcolor{gray!10}\textbf{38.8} (+3.0) & \cellcolor{gray!10}34.0 (-1.8) & 35.8 & 25.6 & 23.5 \\

\bottomrule
\end{tabular}%
}
\end{table}

\FloatBarrier
\section{Constraint Generation and Projection}
\label{app:constraint-generation-details}

\paragraph{Inputs and generation.}
For each selected feature $i$, the LLM receives the descriptions of all features and an example clean row. Descriptions specify names, types, ranges, semantic meanings, units, and available categorical values and their meanings. The prompt requests relational constraints involving feature $i$, excluding simple type, non-null, and declared-range checks. Each response contains a short description and a Python function returning whether a row satisfies the constraint. An atomic constraint describes one coherent relationship; unrelated checks should be returned separately.

\paragraph{Model and independent contexts.}
Generation uses \texttt{o3-2025-04-16} {without internet access}. Its documented knowledge cutoff is June 1, 2024, preceding the TabularBench preprint of August 14, 2024.\footnote{\url{https://developers.openai.com/api/docs/models/o3}; \url{https://arxiv.org/abs/2408.07579}.} This motivates choosing o3 to limit exposure to the published golden constraints, which are never supplied during mining. Each feature--pass pair starts a new conversation without constraints from other pairs.

\paragraph{Validation, repair, and refinement.}
Prompt examples, repair examples, and clean acceptance rows have separate roles; final attack-evaluation rows are not used. A candidate must execute without errors and satisfy more than $99.9\%$ of the acceptance rows. Upon failure, one repair prompt supplies the description, code, an execution error when present, and passing/failing examples from the repair split. It requests minimal changes preserving the intended relationship; refusal, unusable output, or failure after revalidation discards the proposal. Refinement receives the accepted constraints from the current conversation and requests an improvement or an additional relationship. Every proposal follows the same acceptance procedure; an unsuccessful revision leaves the earlier accepted constraint unchanged.

\paragraph{Semantic judgment and deduplication.}
The same LLM model is prompted as a domain professional to assess whether each accepted constraint is semantically reasonable, returning \texttt{True}, \texttt{False}, or \texttt{Uncertain}. The reported sets retain only initial \texttt{True} judgments. Description embeddings retrieve up to five similar constraints per candidate at cosine similarity at least $0.3$; an LLM proposes implication directions, which Z3~\citep{z3solver2008} verifies within schema bounds. Mutual implications form equivalence groups. We retain one representative of each strongest group and remove constraints implied by those retained.

\FloatBarrier

\subsection{Complete algorithm for constraint generation}

\label{app:constraint-generation-algorithm}

\begin{algorithm}[htbp]
\caption{Constraint generation and verification}
\label{alg:constraint-generation}
\small
\begin{algorithmic}[1]
\Require Feature descriptions $S=\{s_i\}_{i=1}^{d}$; prompt examples $\mathcal D_{\mathrm{prompt}}$;
\Statex \hspace{\algorithmicindent} repair rows $\mathcal D_{\mathrm{repair}}$; acceptance rows $\mathcal D_{\mathrm{hold}}$
\Ensure Learned constraints $\CLLM$ and equivalence-test outcomes $E$
\State $\C\gets\varnothing$; $(R_1,R_2)\gets(1,6)$
\For{$p=1,2$}
    \For{$i=1,\ldots,d$}
        \State Start an independent conversation
        \State $c\gets\Call{Propose}{i,S,\mathcal D_{\mathrm{prompt}}}$
        \State $V\gets\Call{ValidateRepair}{c,i,\mathcal D_{\mathrm{repair}},\mathcal D_{\mathrm{hold}}}$
        \For{$r=1,\ldots,R_p$}
            \State $c\gets\Call{Refine}{i,S,\mathcal D_{\mathrm{prompt}},V}$
            \State $V\gets\Call{UpdateAccepted}{V,c,i,\mathcal D_{\mathrm{repair}},\mathcal D_{\mathrm{hold}}}$
        \EndFor
        \State $\C\gets\C\cup V$
    \EndFor
\EndFor
\State $\C\gets\Call{JudgeFilter}{\C}$
\State $\CLLM\gets\Call{Deduplicate}{\C}$
\State $E\gets\Call{EquivalenceTest}{\CLLM}$
\State \Return $(\CLLM,E)$
\end{algorithmic}
\end{algorithm}

\FloatBarrier
\subsection{Constraint-Specific Invalid Data Generation}
\label{app:invalid-data-generation}

For each learned validator $c$, we construct $\mathcal D_{\mathrm{invalid}}^{c}$ to test whether a translation rejects rows that the original validator rejects. These probes target learned constraints and do not use the hidden golden constraints. Translation checks use a deterministic prefix of the first 100 anchors for invalid-data generation.

\paragraph{Perturbation searches.}
For an anchor satisfying $c$, we vary features referenced by $c$ within their declared ranges, respecting integer and categorical encodings. Single-feature searches scan toward lower and upper bounds, refine violating values by bisection, and sample random replacements. We supplement these searches with boundary probes derived from features and constants in the validator, including coordinated feature changes to exercise conditional relationships. The configuration uses 50 directional steps, up to 40 bisection iterations, 256 boundary probes per constraint.

\paragraph{Retention and verification.}
We retain a probe only if $c$ returns false both on the materialized row and after conversion to the float32 representation used by the translated evaluator; execution errors do not count as violations. We retain at most 100 invalid rows per constraint and use the same rows to check the solver and evaluation translations. A probe may violate other learned constraints as well: only violation of its target $c$ is required.

If no invalid row is found, we attempt exhaustive enumeration for supported bounded integer domains of at most $10^6$ assignments. Proven schema tautologies receive corresponding always-satisfied translations, otherwise, accepting a translation without negative probes requires a successful bounded symbolic equivalence check, and an inconclusive check rejects it. Finite clean/invalid-row agreement alone provides empirical evidence of agreement, not a proof over the full domain.

\FloatBarrier

\subsection{Complete Constraint-Projection and Recovery Algorithm}
\label{app:constraint-projection-algorithm}

Algorithms~\ref{alg:constraint-projection}--\ref{alg:projection-recovery} integrate the base attack, cyclic projection, local LLM assistance, recovery, and constraint-informed restarts. The original example $x$ remains the reference for every perturbation-budget check. Let $V(v)=\{c\in\CLLM:c(v;x)=0\}$. The predicate \textsc{FinalAccept} requires structural validity, $V(v)=\varnothing$, $D(v,x)\leq\epsilon$, and $f(v)\neq y$. All constraint checks use the original Python predicates.

\begin{algorithm}[H]
\caption{Attack, cyclic projection, and constraint-informed restarts}
\label{alg:constraint-projection}
\small
\begin{algorithmic}[1]
\Require Original example $(x,y)$; classifier $f$; base attack $B$; constraints;
\Statex \hspace{\algorithmicindent} budget $\epsilon$; restart limit $R$; cyclic limits $P_m$
\Ensure Accepted adversarial example or failure $\bot$
\State $a\gets x$; $F\gets\varnothing$ \Comment{Restart anchor and base-attack freezes}
\For{$k=0,\ldots,R$}
    \State $v\gets B(a,F;x,\epsilon)$ \Comment{Structural constraints and original budget}
    \State If $v=\bot$, $f(v)=y$, or $D(v,x)>\epsilon$, return $\bot$
    \State Initialize repair history and exhausted-recovery records
    \For{$m\in(\mathrm{ordinary},\mathrm{LLM},\mathrm{LLM{+}recovery})$}
        \State $g\gets(m\neq\mathrm{ordinary})$; $h\gets(m=\mathrm{LLM{+}recovery})$
        \For{$\ell=1,\ldots,P_m$}
            \State If \Call{FinalAccept}{$v$}, return $v$
            \State If $V(v)=\varnothing$, end this stage
            \State $n\gets|V(v)|$
            \For{each currently violated constraint $c$}
                \State $(p,\mathcal A,S)\gets\Call{LocalRepair}{v,\{c\},g}$
                \If{$p\neq\bot$ and $f(p)=y$}
                    \State $p\gets\Call{Recover}{v,\mathcal A,S}$ if $h$, otherwise $\bot$
                \EndIf
                \If{$p\neq\bot$ and $|V(p)|<|V(v)|$}
                    \State Record the repair; $v\gets p$; end this constraint pass
                \EndIf
            \EndFor
            \State If $|V(v)|\geq n$, end this stage
        \EndFor
    \EndFor
    \State If \Call{FinalAccept}{$v$}, return $v$
    \State If $k=R$, return $\bot$
    \State $c^\star\gets$ exhausted constraint with greatest accumulated positive distance increase
    \State $i^\star\gets$ eligible feature of $c^\star$ with greatest distance contribution
    \State If no such feature exists, return $\bot$
    \State $a\gets$ retained repair point; if $D(a,x)>\epsilon$, set $a\gets x$
    \State Add feature $i^\star$ to $F$, retaining earlier freezes at their restart values
\EndFor
\State \Return $\bot$
\end{algorithmic}
\end{algorithm}

\paragraph{Stopping criteria.}
A cyclic stage stops when no learned constraint remains violated, a complete pass produces no decrease in $|V(v)|$, or its pass limit is reached. The stages enable ordinary repair, then LLM-assisted repair, then LLM assistance with misclassification-aware recovery. Where enabled, full-group Couenne repair is attempted after local stagnation and must pass the same final acceptance checks. Recovery stops on success, its iteration limit, insufficient recent improvement in the best repair distance, or exhaustion of the classifier-query budget. The outer procedure stops on final acceptance, base-attack failure, its restart limit, or the absence of an eligible feature to freeze. Query-budget exhaustion terminates the entire procedure. Solver calls also have a time limit. The limits $P_m$, $H$, and $R$ denote stage-specific cyclic passes, recovery iterations, and additional base-attack attempts, respectively.
\FloatBarrier

\begin{algorithm}[H]
\caption{Growing local constraint groups and LLM-assisted repair}
\label{alg:local-constraint-repair}
\small
\begin{algorithmic}[1]
\Function{LocalRepair}{$v,\mathcal A,g$}
    \State $\mathcal M\gets\mathcal A$; $\mathcal I\gets\varnothing$; $V_0\gets V(v)$ \Comment{Main and side constraints}
    \State $S\gets$ mutable numerical features referenced by $\mathcal M$
    \Loop
        \State $\mathcal A\gets\mathcal M\cup\mathcal I$
        \State $p\gets\Call{SolveGroup}{v,\mathcal A,S,g}$
        \If{$p=\bot$}
            \If{blocking side constraints $\mathcal B\subseteq\mathcal I$ can be identified}
                \State $\mathcal M\gets\mathcal M\cup\mathcal B$; $\mathcal I\gets\mathcal I\setminus\mathcal B$
                \State Expand $S$ to the mutable numerical features of $\mathcal M$; retry
            \Else
                \State \Return $(\bot,\mathcal A,S)$
            \EndIf
        \Else
            \State $E\gets V(p)\setminus V_0$ \Comment{Recheck all learned constraints}
            \State If $E=\varnothing$, return $(p,\mathcal A,S)$
            \State $\mathcal I\gets\mathcal I\cup E$ \Comment{Add newly broken constraints; keep $S$ fixed}
        \EndIf
    \EndLoop
\EndFunction
\Function{SolveGroup}{$v,\mathcal A,S,g$}
    \State $T\gets$ current solver representations for $\mathcal A$
    \State $p\gets\Call{Couenne}{v,x,T,S}$ \Comment{Two-term local repair objective}
    \State If $p\neq\bot$ and \Call{LocalValid}{$p,v,\mathcal A,S$}, return $p$
    \State If $g=\mathrm{false}$, return $\bot$
    \For{$j=1,2,3$}
        \State $T'\gets\Call{LLMReformulate}{T,\mathcal A,S,\text{failure feedback}}$
        \State $p\gets\Call{Couenne}{v,x,T',S}$
        \If{$p\neq\bot$ and \Call{LocalValid}{$p,v,\mathcal A,S$}}
            \State Retain the validated reformulation; \Return $p$
        \EndIf
        \State Discard the unsuccessful reformulation and update failure feedback
    \EndFor
    \State $p\gets\Call{LLMValuesOnce}{v,\mathcal A,S,\text{minimal change}}$
    \State If $p\neq\bot$ and \Call{LocalValid}{$p,v,\mathcal A,S$}, return $p$
    \State \Return $\bot$
\EndFunction
\end{algorithmic}
\end{algorithm}

\paragraph{Growing the local group.}
Each local repair starts with one violated constraint in the main set $\mathcal M$ and an empty set $\mathcal I$ of immutable constraints. After each successful local solve, we recheck all learned constraints and add those satisfied at the local input $v$ but violated at the proposed repair $p$ to $\mathcal I$. These constraints are added to the solver and enforced together with $\mathcal M$, but $S$ is unchanged: their features outside $S$ remain fixed at their values in $v$. We retry this joint repair before releasing any additional features. Only if it fails do we use validation feedback or promotion probes to select blocking immutable constraints $\mathcal B$ for promotion. We move $\mathcal B$ from $\mathcal I$ into $\mathcal M$, expand $S$ to release their additional mutable numerical features, and retry from the same local input $v$. Rechecking can reveal further newly broken constraints, which are added to $\mathcal I$ even if the total number of violations stays the same or decreases; other constraints already violated at $v$ are handled by the outer cyclic pass.

\paragraph{Local repair and acceptance.}
\textsc{LocalValid} checks structural constraints, the current group $\mathcal A$, and that features outside $S$ remain unchanged. Categorical and immutable features are fixed; under our encoding and $\epsilon=0.5$, categorical changes already exceed the perturbation budget. Local repair uses the two-term objective in Section~\ref{sec:constraint-projection}. When ordinary repair fails, we allow up to three LLM-assisted reformulation attempts. If all three fail, we query the LLM once for a satisfying assignment with minimal range-normalized change over $S$. Returned rows must pass \textsc{LocalValid}; unsuccessful reformulations are discarded. These row checks do not constitute a global equivalence proof. Local acceptance permits continued projection; only \textsc{FinalAccept} permits returning an attack.
\FloatBarrier

\begin{algorithm}[H]
\caption{Label-only recovery after a repair loses misclassification}
\label{alg:projection-recovery}
\small
\begin{algorithmic}[1]
\Require Samples per iteration $N$; iteration limit $H$; initial spread $r_0$;
\Statex \hspace{\algorithmicindent} maximum spread $r_{\max}$; stagnation window and improvement threshold
\Function{Recover}{$v,\mathcal A,S$}
    \State If $S=\varnothing$, record exhausted recovery and return $\bot$
    \State $a\gets v$; $r\gets r_0$
    \For{$t=1,\ldots,H$}
        \State $\mathcal P\gets\varnothing$
        \For{$j=1,\ldots,N$}
            \State $q\gets$ Gaussian perturbation of $a$ on $S$, scaled by $r$ and feature ranges
            \State Enforce numerical bounds and integer types; keep features outside $S$ fixed
            \State If $f(q)=y$, continue to the next sample
            \State If \Call{LocalValid}{$q,v,\mathcal A,S$} and $D(q,x)\leq\epsilon$, return $q$
            \State $p\gets\Call{SolveGroup}{q,\mathcal A,S,\mathrm{true}}$
            \State If $p=\bot$, continue to the next sample
            \State If $f(p)\neq y$ and $D(p,x)\leq\epsilon$, return $p$
            \State $\mathcal P\gets\mathcal P\cup\{(q,p)\}$
        \EndFor
        \If{$\mathcal P\neq\varnothing$}
            \State $(q^\star,p^\star)\gets\arg\min_{(q,p)\in\mathcal P}\|W(q-p)\|_2$
            \State $a\gets q^\star$; $r\gets\min(2r,r_{\max})$
        \EndIf
        \State Update recent score improvement; if stagnated, end recovery
    \EndFor
    \State Record exhausted recovery for the targeted constraints and their mutable features
    \State \Return $\bot$
\EndFunction
\end{algorithmic}
\end{algorithm}

\paragraph{Recovery and restart details.}
For $s=|S|>0$, recovery draws $z\sim\mathcal N(0,I_s)$ and perturbs the search center by $rW_S^{-1}z/\sqrt{s}$ on $S$, then clips numerical bounds and rounds integer values. An unsuccessful iteration with valid repair pairs recenters on the adversarial sample $q$ minimizing $\|W(q-p)\|_2$ and increases the sampling spread. To select a restart constraint, we accumulate positive increases in $D(\cdot,x)$ over its recorded repairs and rank constraints whose recovery was exhausted. Among its eligible features, we select the one whose hypothetical reset to its original value most reduces distance. This reset is used only for ranking. The feature is frozen at its restart value during subsequent base-attack steps; earlier freezes are retained. Projection can still modify these attack-frozen features. The restart anchor is the retained repaired point, with a clean-anchor fallback if it exceeds the original budget.
\FloatBarrier

\subsection{Worked Running Example}
\label{app:running-example}

The boxed running example in \secref{sec:constraint-generation} and
\secref{sec:constraint-projection} is a constructed illustration,
not a benchmark record or a measured LLM/solver execution.
Its samples illustrate possible search outcomes; they are not draws reported
from a particular random seed. The local optima below follow the stated
two-term objective and can be checked by finite enumeration.

\paragraph{Schema, classifier, and acceptance.}
Write each row in the order \((O,T,C,r,V)\), where \(O,T,C\) count open,
total, and closed accounts, \(r\) is the open-account ratio, and \(V\) counts
verified accounts. All five features are mutable; any omitted features remain
fixed. The structural domains are
\[
 O,T,C\in\{0,\ldots,20\},\qquad
 V\in\{0,\ldots,10\},\qquad r\in[0,1].
\]
In this hypothetical account system, every account is either open or closed,
and every open account must be verified. The learned predicates are
\[
\begin{aligned}
 c_R(z)&:\quad
 \begin{cases}
 O=0\ \land\ r=0,&T=0,\\
 r=O/T,&T>0,
 \end{cases}\\
 c_P(z)&:\quad T=O+C,\qquad
 c_V(z):\quad O\le V.
\end{aligned}
\]
Equalities are exact in this illustration. The original row, metric, and
perturbation budget are
\[
\begin{gathered}
 x_{\texttt{origin}}=(2,10,8,0.2,2),\qquad
 W=\operatorname{diag}(1/20,1/20,1/20,1,1/10),\\
 D(z,x_{\texttt{origin}})=\|W(z-x_{\texttt{origin}})\|_2,\qquad
 \epsilon=0.5.
\end{gathered}
\]
Let \(f(z)=\mathbf 1[2O-V\ge5]\) and \(y=f(x_{\texttt{origin}})=0\).
Thus a row is adversarial precisely when \(2O-V\ge5\).
Final acceptance additionally requires all three learned predicates,
structural validity, and the original perturbation budget.

\paragraph{Generation, repair, refinement, and deduplication.}
One possible generation history starts with the strict rule \(O<T\).
A valid clean row \((5,5,0,1,5)\) contradicts it, prompting the single
allowed repair to \(O\le T\), followed by revalidation.
Refinement can add the more informative guarded ratio rule \(c_R\);
independent feature queries supply \(c_P\) and \(c_V\).
Each proposal undergoes the ordinary validation and semantic checks.
Once the stronger predicates are retained, \(O\le T\) is redundant:
\(c_P\) implies it because \(C\ge0\), and \(c_R\) also implies it because
\(r\le1\), including the zero-account case.
These implications hold over the declared domains, rather than merely on
the displayed clean rows. The final example has three retained relationships;
removing the weaker bound does not merge these distinct relationships.

\paragraph{Translation and the conditional LLM-assistance branch.}
A Python validator can branch on \(T=0\) before evaluating \(O/T\).
If a guarded quotient formulation causes a solver failure at the
zero-denominator boundary, an LLM could instead propose
\[
 \widetilde c_R(z):\quad O=rT\ \land\ r\le T.
\]
This is equivalent to \(c_R\) under the example's structural domains.
At \(T=0\), the product equality forces \(O=0\), while \(0\le r\le T\)
forces \(r=0\). For positive integer \(T\), \(T\ge1\), so \(r\le T\)
already follows from \(r\le1\), and the product equality is equivalent to
the quotient relation.
Dropping \(r\le T\) would change the rule: the structurally valid probe
\((0,0,0,1,0)\) satisfies \(O=rT\) but is rejected by \(c_R\).
A second invalid probe, \((2,10,8,0.3,2)\), exercises the positive-denominator
branch. Clean/invalid-row agreement tests the executable translation; the
case analysis above separately establishes equivalence for this toy rule.
An actual validator's tolerance and zero-case convention must also be preserved.
This branch illustrates a possible reformulation, not an observed numerical
failure. If translation already produces this form, the online reformulation
is unnecessary. If reformulation attempts fail, an LLM-proposed row such as
\(p_0\) below must still pass the original active predicates and structural
checks; satisfying those checks alone does not establish attack success.

\paragraph{Initial cyclic repair.}
For any current candidate \(a\), let
\[
 J(z;a)=\tfrac12\|W(z-a)\|_2^2+
         \tfrac12\|W(z-x_{\texttt{origin}})\|_2^2.
\]
The base attack produces \(v=(6,10,4,0.2,3)\), with
\(D(v,x_{\texttt{origin}})=0.300\).
It is adversarial and satisfies \(c_P\), but violates \(c_R,c_V\).
Target \(c_R\) first with \(S=\{O,T,r\}\), keeping \(C=4,V=3\).
Minimizing \(J(\cdot;v)\) under \(c_R\) gives
\((2,10,4,0.2,3)\), which breaks the previously satisfied \(c_P\).
Add \(c_P\) to \(\mathcal A\). Its additional feature \(C\) can remain fixed:
the joint problem is feasible without releasing it.
The joint optimum is
\[
 p_0=(2,6,4,1/3,3),\qquad
 D(p_0,x_{\texttt{origin}})\simeq0.328.
\]
Its classifier score is \(2O-V=1\), so recovery is needed.
The verification rule \(c_V\) was already violated at \(v\); it was not a
previously satisfied relation broken by this local repair, and hence has
not entered the active group \(\{c_R,c_P\}\).

\paragraph{Failed pair, reanchoring, and successful local recovery.}
Suppose the best projectable adversarial sample in one recovery iteration is
\[
 q_1=(5,9,4,0.4,3),\qquad
 p_1=(3,7,4,3/7,3).
\]
The active group remains \(\{c_R,c_P\}\), and only \(O,T,r\) may change.
Every feasible local repair has the form
\[
 z(o)=\bigl(o,o+4,4,o/(o+4),3\bigr),\qquad o\in\{0,\ldots,16\}.
\]
Enumerating \(J(z(o);a)\) gives unique minimizers \(o=2\) for \(a=v\),
\(o=3\) for \(a=q_1\), and \(o=4\) for \(a=q_2\) defined below.
Although \(q_1\) is adversarial, \(p_1\) is not: their classifier scores
are 7 and 3. Nevertheless, the repair gap falls from
\(\|W(v-p_0)\|_2\simeq0.313\) to
\(\|W(q_1-p_1)\|_2\simeq0.144\).
This gap measures the movement needed to repair an adversarial sample,
not its distance from the original row.
Recovery reanchors at \(q_1\), rather than \(p_1\), and increases its
sampling spread subject to the configured cap.
A subsequent sample and its repair are
\[
 q_2=(5,9,4,0.6,3),\qquad
 p_2=(4,8,4,0.5,3).
\]
The gap is now approximately \(0.122\).
Both rows are adversarial; \(p_2\) satisfies the active relations and
\(D(p_2,x_{\texttt{origin}})=0.400\).
The sampled rows themselves also lie within budget:
\(D(q_1,x_{\texttt{origin}})\simeq0.339\) and
\(D(q_2,x_{\texttt{origin}})\simeq0.485\).
Recovery therefore returns \(p_2\) to the cyclic procedure.
The number of violated learned predicates decreases from two at \(v\)
to one at \(p_2\), but \(c_V\) remains violated, preventing final acceptance.

\paragraph{The next constraint and exhausted recovery.}
Target \(c_V\) at \(p_2\) with \(S=\{O,V\}\).
Its first local optimum, \((3,8,4,0.5,3)\), breaks both \(c_R\) and \(c_P\),
so they join the active group. With \(T=8,C=4,r=0.5\) still fixed,
these relations require \(O=4\). The joint optimum is
\[
 p_3=(4,8,4,0.5,4),\qquad
 D(p_3,x_{\texttt{origin}})\simeq0.436.
\]
Its classifier score is 4, so misclassification is lost.
Every feasible repair in this local problem has \(O=4,V\ge4\), implying
\(2O-V\le4\). Consequently, recovery over \(S=\{O,V\}\) cannot succeed
and terminates at its local iteration or stagnation limit.
Classifier queries remain available for a restart.
This is a limitation of the current local problem, not global infeasibility.
If a full-group minimum-distance fallback is attempted at \(p_2\), its
optimum \((3,9,6,1/3,3)\) is also non-adversarial.

\paragraph{Blame, the base-attack freeze, and final acceptance.}
The \(c_V\)-targeted repair increased distance from \(0.400\) to approximately
\(0.436\). It is the only target with exhausted recovery in this trace,
so it is selected for blame.
At the retained point \(p_3\), the eligible features' normalized
displacements from the original are \(0.1\) for \(O\) and \(0.2\) for \(V\).
Hypothetically resetting them reduces the full distance by approximately
\(0.0116\) and \(0.0486\), respectively.
Thus \(V\) is frozen at its restart value 4 during the next base attack;
the hypothetical reset is used only for ranking.
Starting from \(p_3\), a possible base-attack result is
\[
 v^+=(5,10,5,0.5,4),\qquad D(v^+,x_{\texttt{origin}})\simeq0.418.
\]
It respects the freeze, is adversarial, and satisfies \(c_R,c_P\), but
violates \(c_V\). The first repair of \(c_V\), \((3,10,5,0.5,3)\),
again breaks the other two relations. Adding them while keeping
\(T=10,C=5,r=0.5\) fixed forces \(O=5\), and joint repair yields
\[
 p^+=(5,10,5,0.5,5),\qquad
 D(p^+,x_{\texttt{origin}})\simeq0.474<0.5.
\]
All learned predicates now hold, and \(2O-V=5\), so the attack succeeds.
Projection is allowed to change \(V\) despite the base-attack freeze.
Every distance and budget check remains anchored to \(x_{\texttt{origin}}\).
\FloatBarrier

\FloatBarrier
\section{Label-Only Attack Extensions}
\label{app:cgba-extension}
\label{app:cgba-algorithm}

\subsection{Label-Only \cgba{} Full Algorithm: With Extensions}
\label{app:cgba-full-algorithm}

Algorithm~\ref{alg:cgba-extensions} combines multi-direction search,
the boundary walk, and the \cgba{} step through the following operations:

\begin{itemize}[leftmargin=*,nosep]
    \item \textsc{InitializeAdversarial}: finds a starting point
    misclassified by the model, or returns failure ($\bot$).

    \item \textsc{BoundaryRefine}: uses binary search between the clean
    input and an adversarial point to approach the decision boundary,
    returning the last adversarial endpoint.

    \item \textsc{EstimateNormal}: probes around the current boundary
    point and combines the perturbation directions, signed by whether
    their labels are adversarial, to estimate a boundary-normal direction.

    \item \textsc{SearchDirections} (Appendix~\ref{app:cgba-Multi-Direction-Semicircle-Search}): selects normal-based, coordinate-based,
    and random directions at the first search location; subsequent
    locations use fresh random directions.

    \item \textsc{CGBA step} (Appendix~\ref{app:cgba-step}): searches a semicircle in one selected plane
    and returns the closest adversarial candidate it queried,
    or $\bot$ if none was found.

    \item \textsc{BoundaryHop} (Appendix~\ref{app:cgba-algorithm-multi-hop}): moves outward in a new direction until
    an adversarial probe is found, then calls \textsc{BoundaryRefine}
    to obtain the next exploration point. A failed hop returns $\bot$.
\end{itemize}

Every candidate is structurally projected before querying the model.
The returned base-attack candidate undergoes the learned-constraint
checks and recovery described in
Appendix~\ref{app:constraint-projection-algorithm}.

\begin{algorithm}[H]
\caption{Label-only \cgba{} with multiple directions and boundary hops}
\label{alg:cgba-extensions}
\small
\begin{algorithmic}[1]
\Require Clean input $(x,y)$; label oracle $f$; normalized distance $D$;
\Statex \hspace{\algorithmicindent} structural projector; query budget $Q$;
\Statex \hspace{\algorithmicindent} outer iteration limit $I$; maximum search locations $H$
\Ensure Best retained adversarial candidate $b$, or failure
\State $b\gets\Call{InitializeAdversarial}{x,y}$
\If{$b=\bot$}
    \State \Return failure
\EndIf
\State $b\gets\Call{BoundaryRefine}{x,b}$
\For{$t=1,\ldots,I$ while queries remain}
    \State $\widehat n\gets\Call{EstimateNormal}{x,b,y}$
    \State $u\gets b$; $b^\star\gets b$
    \For{$h=0,\ldots,H-1$ while queries remain}
        \State $\mathcal D_h\gets\Call{SearchDirections}{h,u,\widehat n}$
        \For{each $d\in\mathcal D_h$ while queries remain}
            \State $c\gets\Call{CGBA step}{x,u,d}$
            \If{$c\neq\bot$ and $D(c,x)<D(b^\star,x)$}
                \State $b^\star\gets c$
            \EndIf
        \EndFor
        \If{$h<H-1$ and queries remain}
            \State $u'\gets\Call{BoundaryHop}{x,u}$
            \If{$u'=\bot$}
                \State \textbf{break}
            \EndIf
            \State $u\gets u'$
        \EndIf
    \EndFor
    \State $c\gets\Call{BoundaryRefine}{x,b^\star}$
    \If{$f(c)\neq y$ and $D(c,x)<D(b,x)$}
        \State $b\gets c$
    \EndIf
\EndFor
\State \Return $b$
\end{algorithmic}
\end{algorithm}

\noindent
Here $u$ is the exploration point, $b^\star$ the best candidate within the
current walk, and $b$ the retained outer candidate. All label queries share
$Q$. Per-query budget checks are omitted from the pseudocode for brevity;
execution stops when $Q$ is exhausted and returns the last certified retained candidate.
\FloatBarrier

\subsection{CGBA step}
\label{app:cgba-step}

We reformulate the \cgba{} step of \citet{reza2023cgba} using our notation and structural constraints consideration.
The goal is to find an adversarial point closer to the clean input $x$,
starting from an adversarial point $u$. Let $W$ scale features into normalized
coordinates, and define $r=\|W(u-x)\|_2$ (current distance) and
$v=W(u-x)/r$ (unit direction from $x$ to $u$).

\paragraph{Constructing the search path.}
Let $d$ be a unit search direction in normalized coordinates. Original
\cgba{} uses an estimated boundary-normal direction; our additional
directions are described in
Appendix~\ref{app:cgba-Multi-Direction-Semicircle-Search}.
Remove the component of $d$ parallel to $v$ and normalize:
\[
\tau=\frac{d-(d^\top v)v}{\|d-(d^\top v)v\|_2}.
\]
Thus $\tau$ points sideways relative to $v$, and the two perpendicular
directions define the search plane. If the denominator is zero, this
direction cannot define a plane and is skipped.

For an angle $\phi$ measured from $v$, propose the normalized displacement
\[
z(\phi)=r\cos\phi\,
        \bigl(\cos\phi\,v+\sin\phi\,\tau\bigr),
\qquad 0\leq\phi<\frac{\pi}{2}.
\]
The expression in parentheses rotates the direction by $\phi$; the factor
$r\cos\phi$ simultaneously shortens the displacement. In particular,
\[
\|z(\phi)\|_2=r\cos\phi,
\qquad
\left\|z(\phi)-\frac r2v\right\|_2=\frac r2.
\]
The path therefore follows a semicircle with diameter from the clean
input to $u$ in normalized coordinates. It starts at $u$ when $\phi=0$
and approaches $x$ as $\phi$ approaches $\pi/2$.

\paragraph{Finding an adversarial point on the path.}
Each proposal is mapped back to feature coordinates and structurally projected:
\[
p(\phi)=P_{\mathrm{struct}}\bigl(x+W^{-1}z(\phi);x\bigr).
\]
The search probes increasing angles and tests whether $f(p(\phi))\neq y$.
It retains the closest adversarial candidate encountered. Once a probe is
non-adversarial, its angle and the initial adversarial angle $\phi=0$
form a bracket. Angular bisection tests the midpoint angle and replaces
the endpoint with the same adversarial status, repeatedly narrowing the
bracket. Every adversarial midpoint is also considered for the retained
candidate.

The step returns the closest adversarial candidate it queried, or failure
if none was found. Structural projection can change the ideal geometry,
so both distance and adversariality are checked on the projected candidate.
The procedure seeks a local improvement; it does not assume that every
shorter proposal remains adversarial.

\subsection{Multi-Hop Boundary Walk}
\label{app:cgba-algorithm-multi-hop}

A local boundary search can stall when reaching a better region requires
first moving farther from the clean input. The multi-hop boundary walk permits
these temporary increases in distance while retaining the best adversarial
candidate found by its local searches. Each hop chooses a new direction,
finds an adversarial point farther along it, and contracts toward the clean
input to locate a new boundary point.

\begin{figure}[H]
    \centering
    \includegraphics[width=0.75\linewidth]{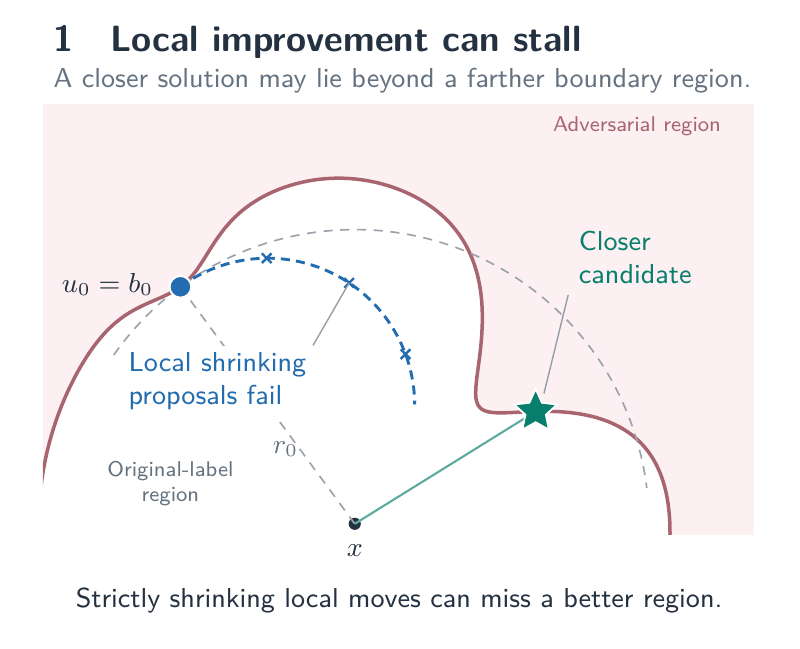}
    \caption{Multi-Hop - Stall}
    \label{fig:multihop-step-1}
\end{figure}

\paragraph{Exploration point and retained candidate.}
Let $x$ (clean input) satisfy $f(x)=y$, where $f$ (label-only classifier)
returns $y$ (the correct label). At hop $h$ (walk index), let
$u_h$ (current exploration point) be adversarial and let
$b_h$ (best retained candidate) initially satisfy $u_0=b_0$.
With $W$ (diagonal matrix of inverse feature scales), define
\[
D(u,x)=\|W(u-x)\|_2,\qquad
r_h=D(u_h,x),\qquad
v_h=\frac{W(u_h-x)}{r_h}.
\]
Here $D$ (normalized distance) compares perturbations across feature units,
$r_h$ (exploration radius) measures the distance from $x$ to $u_h$, and
$v_h$ (unit radial direction) points from $x$ toward $u_h$ in normalized
coordinates. Every distance remains measured from the original $x$.

\paragraph{Rotate and move outward.}
Draw $t_h$ (random unit lateral direction) perpendicular to $v_h$ within
the available feature subspace, aiming to explore a new direction around
$x$ rather than move directly toward or away from it. Using $\alpha>0$ (rotation magnitude),
construct $w_h$ (new unit exploration direction) and
$q_h(\delta)$ (outward probe):
\[
w_h=\frac{v_h+\alpha t_h}{\sqrt{1+\alpha^2}},
\qquad
q_h(\delta)=P_{\mathrm{struct}}\!
\left(x+(1+\delta)r_hW^{-1}w_h;x\right),\quad \delta>0.
\]
Here $\delta$ (relative outward expansion) increases the proposed radius,
$W^{-1}$ (inverse scaling) restores original feature units, and
$P_{\mathrm{struct}}$ (structural projection) enforces feature constraints.
The rotation angle is $\arctan\alpha$. Because $t_h$ is tangent to a sphere
around $x$, not necessarily to the decision boundary, rotation alone can
leave the adversarial region. Outward expansion seeks an adversarial
endpoint in the new direction. We try increasing displacements and retain
the first $q_h$ with $f(q_h)\neq y$. If none succeeds, the walk stops.

\paragraph{Return toward the boundary and search again.}
Binary search between $x$ and $q_h$ repeatedly tests a structurally projected
midpoint. An adversarial midpoint replaces the adversarial endpoint;
otherwise it replaces the non-adversarial endpoint. The last adversarial
endpoint becomes
\[
u_{h+1}=\operatorname{BoundaryRefine}(x,q_h),
\]
where $\operatorname{BoundaryRefine}$ (label-based boundary refinement)
removes excess outward displacement. Integer rounding can limit precision,
and multiple label transitions need not yield the closest crossing.
Crucially, $D(u_{h+1},x)$ may exceed $D(u_h,x)$. Local \cgba{} search
then explores this new boundary location, which a strictly improving
trajectory might never reach.

\begin{figure}[H]
    \centering
    \includegraphics[width=0.75\linewidth]{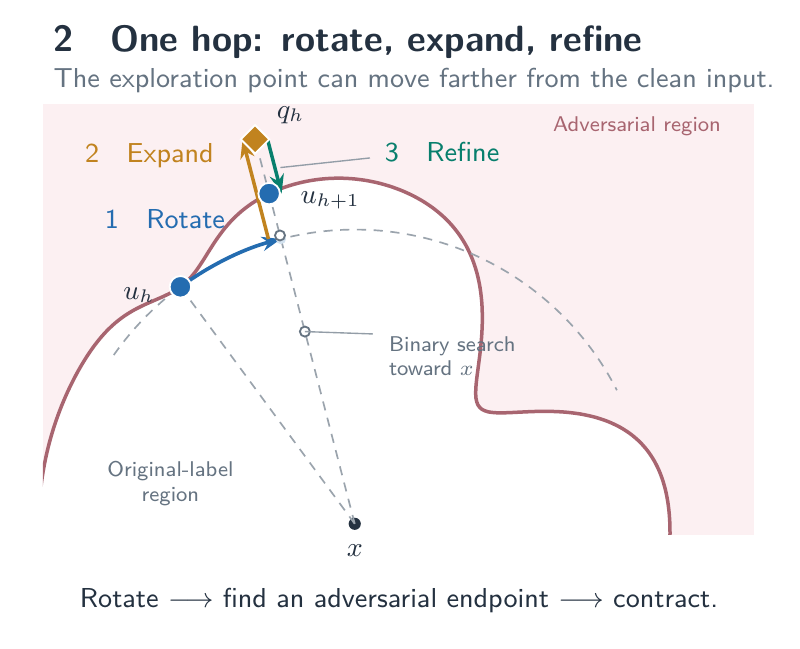}
    \caption{Multi-Hop - One Hop}
    \label{fig:multihop-step-2}
\end{figure}

\paragraph{Keep improvements without restricting the walk.}
Let $\mathcal S_h$ (adversarial candidates found by local searches at $u_h$)
supply the retained-point update:
\[
b_{h+1}\in\operatorname*{arg\,min}_{u\in\{b_h\}\cup\mathcal S_h}D(u,x),
\qquad
D(b_{h+1},x)\leq D(b_h,x).
\]

\begin{figure}[H]
    \centering
    \includegraphics[width=0.75\linewidth]{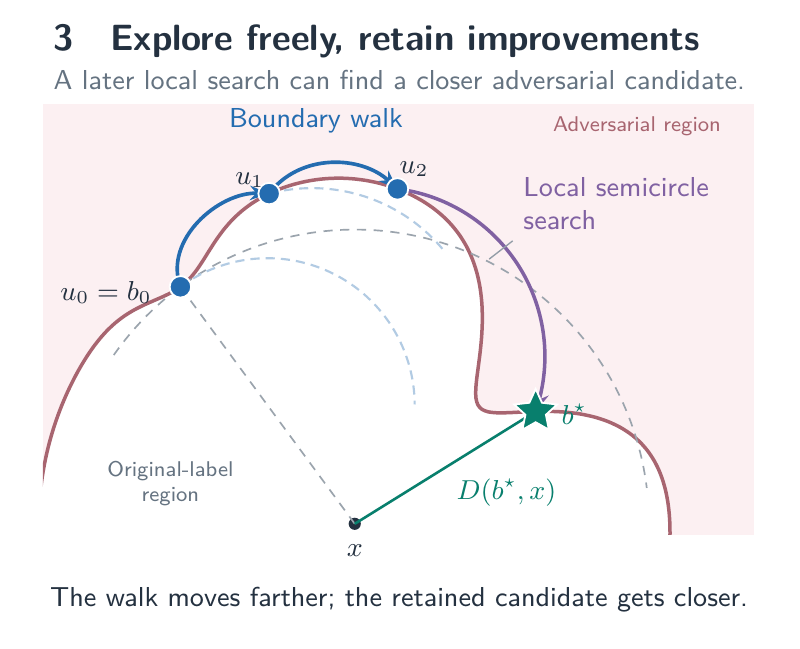}
    \caption{Multi-Hop - Many Hops}
    \label{fig:multihop-step-3}
\end{figure}

Thus exploration may worsen distance while the retained result never does.
The next hop originates from $u_h$, independently of improvements to $b_h$.
Repeated hops change the boundary locations explored without guaranteeing
a global optimum. After the walk, the retained candidate is refined toward
$x$ and adopted only if it remains adversarial and improves the pre-walk
result. Final acceptance also requires the perturbation budget and learned
constraints.
\FloatBarrier

\subsection{Multi-Direction Semicircle Search.}

\label{app:cgba-Multi-Direction-Semicircle-Search}

We broaden CGBA's semicircle search~\citep{reza2023cgba} by considering coordinate and random directions alongside the estimated boundary normal. This reduces reliance on a single normal estimate and provides alternative search planes when local progress stalls.

All directions are constructed in scaled feature coordinates. At hop $h$, let $\widehat v_h$ denote the unit direction from the clean input to the current boundary point, and let $M$ mask features that cannot be modified. For a proposed direction $a$, we construct
\[
T_h(a)
=
\frac{Ma-\bigl(\widehat v_h^\top Ma\bigr)\widehat v_h}
{\left\|Ma-\bigl(\widehat v_h^\top Ma\bigr)\widehat v_h\right\|_2}.
\]
Directions with a zero or numerically negligible denominator are discarded. This construction makes $T_h(a)$ orthogonal to the radial direction $\widehat v_h$.

At the first hop, the search directions comprise the estimated unit normal $\widehat n$, coordinate directions $T_0(e_j)$, and random directions $T_0(g_k)$:
\[
\mathcal D_0
=
\{\widehat n\}
\cup \{T_0(e_j):j\in J\}
\cup \{T_0(g_k):k=1,\ldots,K\},
\]
where $e_j$ is a coordinate basis vector, $J$ contains up to twelve modifiable coordinates sampled without replacement, and each $g_k$ is an independent standard Gaussian vector. Subsequent hops use newly sampled random directions.

Each direction defines a search plane with $\widehat v_h$, within which we perform the CGBA semicircle search and hop label-based boundary-refinement steps when a bracket is found.

\end{document}